%% file: new_version.tex
\documentclass[11pt,letterpaper]{article}

\usepackage[T1]{fontenc}
\usepackage[utf8]{inputenc}
\usepackage{amsmath,amssymb}
\usepackage{amsthm}
\usepackage{mathtools}
\usepackage{newtxtext,newtxmath}          
\usepackage{microtype}

\usepackage[letterpaper,top=0.75in,bottom=1in,left=1in,right=1in]{geometry}

\usepackage{url}
\usepackage{natbib}
\usepackage{graphicx}
\usepackage{booktabs}
\usepackage{xcolor}
\usepackage{multirow}
\usepackage[font=small,labelfont=bf]{caption}
\usepackage{subcaption}
\usepackage{placeins}   
\usepackage{algorithm}
\usepackage{algpseudocode}

\input{math_commands.tex}

\usepackage{titlesec}
\titleformat{\section}{\normalfont\large\bfseries}{\thesection}{0.6em}{}
\titlespacing*{\section}{0pt}{2.4ex plus .4ex minus .2ex}{1.2ex}
\titleformat{\subsection}{\normalfont\normalsize\bfseries}{\thesubsection}{0.5em}{}
\titlespacing*{\subsection}{0pt}{1.8ex plus .3ex minus .2ex}{0.8ex}
\titleformat{\subsubsection}{\normalfont\normalsize\bfseries\itshape}{\thesubsubsection}{0.5em}{}
\titlespacing*{\subsubsection}{0pt}{1.4ex plus .2ex minus .1ex}{0.6ex}

\usepackage{fancyhdr}
\renewcommand{\headrulewidth}{0pt}
\fancypagestyle{firststyle}{\fancyhf{}\fancyfoot[C]{\small\thepage}\renewcommand{\headrulewidth}{0pt}}

\definecolor{accent}{HTML}{C2570B}        
\definecolor{absbg}{HTML}{FBF6EF}         
\definecolor{rulegray}{HTML}{1A1A1A}
\usepackage[colorlinks=true,linkcolor=accent,citecolor=accent,urlcolor=accent]{hyperref}

\newtheorem{theorem}{Theorem}

\newtheorem{lemma}[theorem]{Lemma}

\newtheorem{remark}[theorem]{Remark}

\newcommand{\papertitle}{ResLorB: \textbf{Res}idual Connections with Nonlinear \textbf{Lo}w-\textbf{r}ank \textbf{B}ranches}

\newcommand{\paperauthors}{%
  Zhoutong Wu\textsuperscript{1}\quad
  Qiulin Shang\textsuperscript{1}\quad
  Boao Kong\textsuperscript{1}\quad
  Yuxi Liu\textsuperscript{1}\\[2pt]
  Tianshu Li\textsuperscript{2}\quad
  Yichun Yin\textsuperscript{2}\quad
  Lifeng Shang\textsuperscript{2}\quad
  Kun Yuan\textsuperscript{1}}
\newcommand{\paperaffiliations}{%
  \textsuperscript{1}Peking University \qquad
  \textsuperscript{2}Huawei Technologies Co.,Ltd.}
\newcommand{\paperemail}{\{ztwu, qiulin.shang, kongboao, yuxiliu666\}@stu.pku.edu.cn}
\newcommand{\papercorrespondence}{Kun Yuan}

\newcommand{\logoleft}{logos/pku.png}
\newcommand{\logoright}{logos/huawei.png}
\newcommand{\logoleftheight}{1.4cm}
\newcommand{\logorightheight}{1.4cm}

\usepackage[most]{tcolorbox}
\newtcolorbox{paperabstract}[1][]{%
  enhanced,
  breakable,
  colback=absbg, colframe=absbg,
  boxrule=0pt, arc=5pt,
  boxsep=0pt,
  left=13pt, right=13pt, top=10pt, bottom=10pt,
  width=\textwidth,
  drop fuzzy shadow={black!16},
  before skip=13pt, after skip=15pt,
  #1
}

\makeatletter
\newcommand{\makeheader}{%
  \thispagestyle{firststyle}%
  \noindent
  \raisebox{-0.5\height}{\includegraphics[height=\logoleftheight]{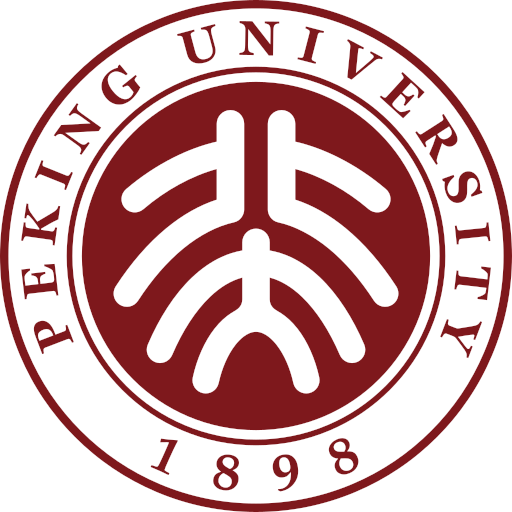}}\hfill
  \raisebox{-0.5\height}{\includegraphics[height=\logorightheight]{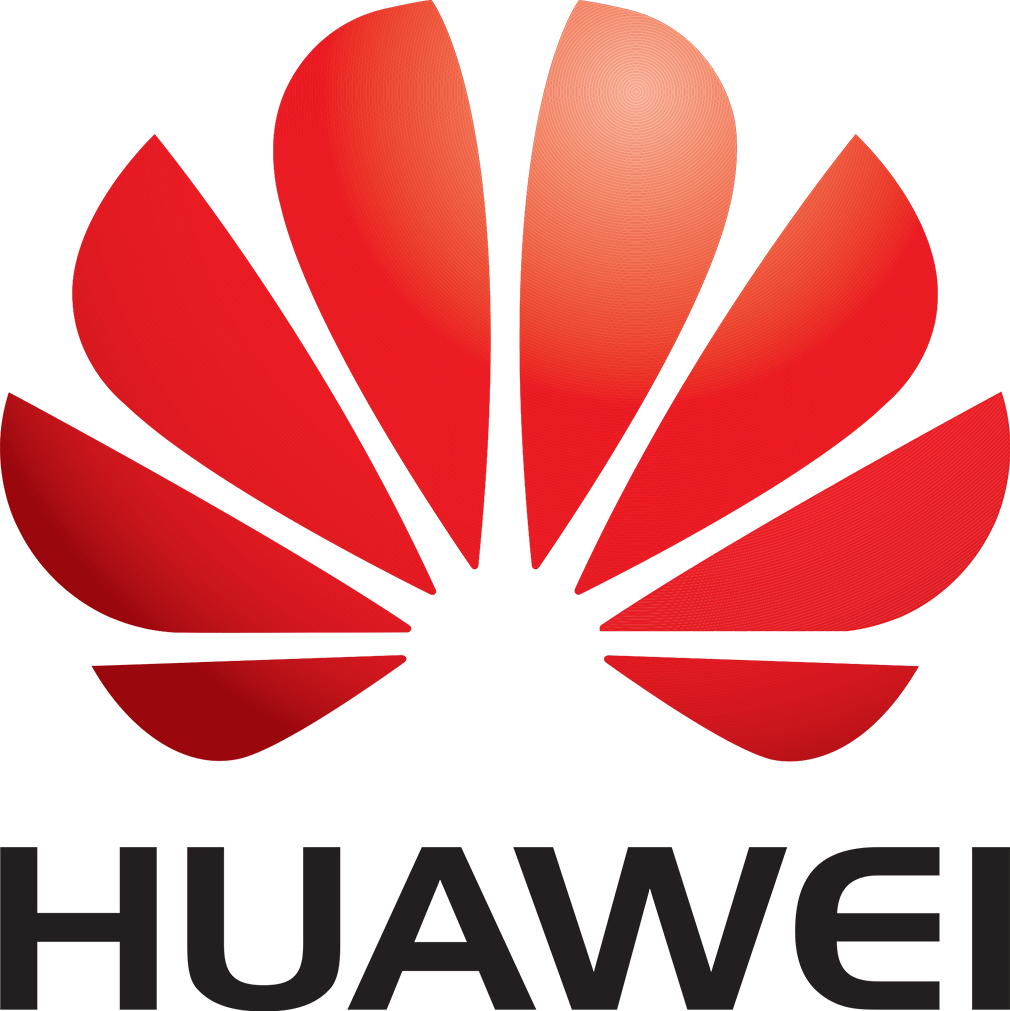}}%
  \par\vspace{10pt}%
  {\color{rulegray}\noindent\rule{\textwidth}{0.9pt}}%
  \par\vspace{16pt}%
  \begin{center}
    {\bfseries\fontsize{17.5}{21.5}\selectfont
     \papertitle\par}
    \vspace{14pt}
    {\normalsize \paperauthors\par}
    \ifdefvoid{\paperaffiliations}{}{%
      \vspace{5pt}
      {\small \paperaffiliations\par}%
    }
    \ifdefvoid{\paperlinks}{}{%
      \vspace{8pt}
      {\small \textbf{Code:}~\paperlinks\par}%
    }
    \ifdefvoid{\paperemail}{}{%
      \vspace{4pt}
      {\small
       \textbf{E-mail:}~\paperemail\par
       \vspace{2pt}
       \textbf{Correspondence:}~\papercorrespondence\par}%
    }
  \end{center}
  \vspace{4pt}%
}
\makeatother

\begin{document}

\makeheader

\begin{paperabstract}
  \begin{center}
    {\bfseries\large Abstract}
  \end{center}
  \vspace{-0.4em}
  {\fontsize{10}{12.2}\selectfont
Redesigning residual connections can improve the way information is propagated across deep Transformer layers. Methods such as Hyper-Connection and Attention Residuals enrich connectivity through multi-state recurrence or
cross-layer connections.
However, these approaches primarily modify connections at the level of whole hidden
states, motivating the exploration of complementary connectivity mechanisms at different granularities. 
Frac-Connection explores finer-grained connectivity by
partitioning hidden states into multiple streams and
applying structured interactions, while relying on a
fixed coordinate-wise interaction pattern.
In this work, we propose ResLorB (\textbf{Res}idual Connections with Nonlinear \textbf{Lo}w-\textbf{r}ank \textbf{B}ranches), which introduces a lightweight nonlinear low-rank transformation at the input of
each Transformer block to enable learnable neuron-level interactions. With only minimal additional parameters and computational overhead, ResLorB consistently improves model performance without requiring specialized optimization or infrastructure support. It is naturally compatible with existing multi-state architectures, including mHC, and the low-rank branch can further serve as an additional interactable state to enable richer interaction patterns. Extensive experiments on DeepSeek-V3-style models, covering scales up to 9B parameters, demonstrate consistent improvements over strong baselines, including an absolute reduction of 0.011 in training LM loss and 2\% improvement in downstream average performance at the 9B scale, while introducing only 1\% additional parameters and small latency overhead. On 3B-scale models, ResLorB improves downstream performance by approximately 1\% on average. Combining ResLorB with existing multi-state architectures further yields consistent improvements.

  \par}
\end{paperabstract}

\section{Introduction}
\label{sec introduction}
Large language models (LLMs) have achieved remarkable success through the scaling of Transformer architectures \citep{vaswani2017attention,brown2020language,touvron2023llama}, with residual connections \citep{he2016deep} playing a fundamental role in enabling effective and stable information propagation. However,
scaling Transformer models also incurs substantial
computational and memory costs, motivating architectural
designs that improve model performance with minimal
additional overhead.

A line of work explores this trade-off by introducing architectural modifications that diversify connection patterns across layers or hidden states. Methods such as Hyper-Connection (HC) \citep{DBLP:conf/iclr/ZhuHHZMWMZ25} and Attention Residuals \citep{team2026attention} introduce multi-state recurrence or cross-layer connections, enriching interactions and improving model performance.
While these approaches improve connection diversity across representations, 
they primarily operate at the level of whole hidden states, treating each Transformer block input as an atomic unit and focusing on inter-layer or inter-state interactions. As different modifications may affect overlapping parts of the residual pathway, their compatibility is potentially limited \citep{team2026attention, su2025hyperconnection}. It is therefore worth exploring complementary connectivity
mechanisms at different granularities.

Inspired by the multi-state interaction paradigm of HC, Frac-Connection (FC) \citep{zhu2025frac} explores finer-grained connectivity through neuron-level feature mixing. Specifically, FC partitions each hidden state into multiple lower-dimensional streams through a fixed reshape operation and applies structured interactions over them. However, the reshape operation fixes which neurons can
interact with each other.
Such a fixed interaction structure is natural for HC, whose
streams are initialized from repeated copies of the same
embedding. FC, in contrast, constructs its streams by
partitioning different coordinates of a single hidden state. It is not clear whether this predefined interaction pattern aligns well with FC's learned representations.
Moreover, the stream-wise operations in FC introduce implementation complexity similar to that of HC. 
These considerations motivate a more flexible approach to
intra-state interaction modeling.

In this work, we propose ResLorB (\textbf{Res}idual Connections with Nonlinear \textbf{Lo}w-\textbf{r}ank \textbf{B}ranches), 
which introduces a nonlinear low-rank branch at the
input of each Transformer block to enable adaptive
neuron-level interactions within the residual stream. This design consistently improves model performance while introducing only small additional parameters and computational overhead. Since ResLorB operates at the intra-state level, it is naturally compatible with existing inter-state approaches such as mHC \citep{xie2025mhc}. Moreover, when integrated with multi-state architectures, the low-rank branch can serve as an additional interactable state, leading to richer interaction patterns and further performance gains. We further provide a theoretical analysis of the
representational benefits of low-rank branches in an
in-context learning setting.

We conduct experiments on LLaMA-series
\citep{touvron2023llama} and DeepSeek-V3
\citep{liu2024deepseek} variants, covering models
with up to 9B parameters and training budgets of up to
450B tokens. On LLaMA models, ResLorB achieves
comparable or superior performance against existing intra-state
methods including FC, with its
advantage over FC growing at larger scales. This
scaling trend is further supported by our experiments
on DeepSeek-V3-style 3B models trained on 200B tokens, where ResLorB achieves larger reductions in training
LM loss than FC (by 0.007 under Pre-Norm and 0.015 under Sandwich-Norm) and than the baseline (by 0.014
and 0.015, respectively), with only about 1\% additional parameters and small inference overhead compared to the baseline. At 9B, ResLorB reduces the training LM loss by 0.011 and improves
average downstream performance by 2\% over the baseline. Furthermore,
ResLorB can be effectively combined with both mHC and
FC, yielding non-degenerate improvements in training
performance and downstream evaluation.
These results demonstrate ResLorB's scalability and
compatibility with existing residual architectures.

Our contributions are summarized as follows:
\begin{enumerate}
    \item We propose ResLorB, a lightweight nonlinear low-rank branching mechanism that enables adaptive neuron-level interactions within the residual stream. We further theoretically analyze its representational benefits in an in-context learning setting.
    \item We show that ResLorB improves model performance on its own and can be combined with both mHC and FC to achieve further performance improvements. In multi-state architectures, the low-rank branch can also serve as an additional interactable state.
    \item Extensive experiments across models with up to 9B parameters and training budgets of up to 450B tokens demonstrate ResLorB's consistent improvements in training and downstream performance at low additional parameter and inference costs.
\end{enumerate}

\section{Related Work}
\label{sec related works}
\paragraph{Residual and Cross-Layer Connections}
Residual connections facilitate stable optimization in deep neural networks and form the backbone of modern Transformer architectures. Building on this mechanism, cross-layer connectivity has been explored to enhance information flow across different depths of a network. Representative approaches include DenseNet \citep{huang2017densely}, ELMo \citep{DBLP:conf/naacl/PetersNIGCLZ18}, OptDNN \citep{wu2024designing} and DenseFormer \citep{pagliardini2024denseformer}, which aggregate or reuse representations across layers through fixed connection patterns. Similar ideas have also been applied to other Transformer components beyond block inputs such as Attention Value \citep{zhou2025value} and MoE routers \citep{jin2025moe++}. More recent methods such as MUDDFormer \citep{DBLP:conf/icml/0001MLY25} and Attention Residuals \citep{team2026attention} introduce input-dependent weights to enable more adaptive cross-layer interactions. Despite these advances, these methods typically operate at the granularity of whole hidden states. In contrast, our method enables adaptive neuron-level interactions within each hidden state, providing a finer-grained form of connection diversity.

\paragraph{Multi-State \& Intra-State Methods}
Standard Transformers can be viewed as single-state models, where a single residual stream is updated across layers. Multi-state methods such as HC \citep{DBLP:conf/iclr/ZhuHHZMWMZ25}, mHC \citep{xie2025mhc}, and SiameseNorm \citep{li2026siamesenorm} extend this design by introducing multiple parallel streams to enable richer interaction and selection among different hidden-state representations. While these methods focus on inter-state interactions, recent work has also explored richer interactions within each hidden state.
For example, LAUREL \citep{DBLP:conf/icml/MenghaniKK25} introduces a parallel low-rank branch \emph{alongside} the residual stream, while Frac-Connection (FC)
\citep{zhu2025frac} partitions hidden states into
multiple streams and applies structured interactions
among them. ResLorB introduces a lightweight nonlinear low-rank transformation to the Transformer block input to learn adaptive neuron-level interactions within the residual stream.

\paragraph{Low-Rank Adaptation}
Low-rank parameterization is widely used in parameter-efficient fine-tuning of large models \citep{DBLP:conf/icml/HoulsbyGJMLGAG19, DBLP:conf/iclr/HuSWALWWC22}. LoRA introduces low-rank updates to linear layers to reduce the number of trainable parameters while maintaining model performance \citep{DBLP:conf/iclr/HuSWALWWC22}. Subsequent variants, including ResLoRA \citep{shi2024reslora}, DoRA \citep{DBLP:conf/icml/LiuWY0WCC24}, AdaLoRA \citep{zhang2023adalora}, and nonlinear variants \citep{liu2025cola}, further explore different forms of low-rank adaptation.
These methods are primarily developed for fine-tuning rather than full-model pretraining. More recently, NOBLE \citep{smith2026noble} extends nonlinear low-rank adaptation to pretraining by introducing low-rank adapters to all linear transformations in the model. 
However, it requires careful optimization design such as initialization and learning rate scheduling. Our method adopts a simpler
design, introducing a lightweight nonlinear low-rank
transformation at the block input without requiring
specialized optimization.


\section{Preliminaries}
\label{sec:preliminaries}

\subsection{Residual Connections and Transformers}
Let $\mathbf{x}_l \in \mathbb{R}^{d}$ denote the input hidden state entering the $l$-th layer. We denote by $\mathcal{F}_l: \mathbb{R}^{d} \to \mathbb{R}^{d}$ the entire Transformer block (e.g., MHA or FFN) of the $l$-th layer, including the normalization layers.
The standard Transformer employs residual connections as
\[\mathbf{x}_{l+1}
=
\mathbf{x}_l+\mathcal{F}_l(\mathbf{x}_l).\]
We consider both the Pre-Norm and Sandwich-Norm \citep{team2025gemma} variants, i.e., 
\begin{align*}
\text{Pre-Norm:} \quad 
\mathcal{F}_l(\mathbf{x})
&=
\mathrm{Block}(\mathrm{Norm}(\mathbf{x})), \\
\text{Sandwich-Norm:} \quad 
\mathcal{F}_l(\mathbf{x})
&=
\mathrm{Norm}(\mathrm{Block}(\mathrm{Norm}(\mathbf{x}))).
\end{align*}

\subsection{Hyper-Connection and Frac-Connection}
Hyper-Connection (HC) extends the standard residual stream into $m$ parallel streams. Specifically, let $\mathbf{S}_l \in \mathbb{R}^{m \times d}$ denote this multi-state tensor, where the first dimension corresponds to the $m$ independent streams. The initial state is formed by repeating the input embedding $\mathbf{x}_0$ across streams:

\begin{equation}
    \mathbf{S}_0 = [\mathbf{x}_0; \mathbf{x}_0; \cdots; \mathbf{x}_0] \in \mathbb{R}^{m \times d}.
\end{equation}
Under the HC paradigm, the multi-state transition is formulated using three connection matrices $\mathbf{H}^{pre}_l, \mathbf{H}^{post}_l\in \mathbb{R}^{1\times m}, \mathbf{H}^{res}_l \in \mathbb{R}^{m \times m}$ that operate along the stream dimension:
\begin{equation} \label{eq hyper connections}
    \mathbf{S}_{l+1} = \mathbf{H}^{res}_l \mathbf{S}_l + \left(\mathbf{H}^{post}_l\right)^{\top} \mathcal{F}_l(\mathbf{H}^{pre}_l \mathbf{S}_l).
\end{equation}
These matrices can be either fixed across layers or generated dynamically from the current hidden states. To improve training stability, the Manifold-Constrained Hyper-Connection (mHC) further constrains $\mathbf{H}^{res}_l$ to be doubly stochastic using the Sinkhorn-Knopp algorithm \citep{xie2025mhc}.

\begin{figure}[t]
      \centering
      \includegraphics[width=0.8\textwidth]{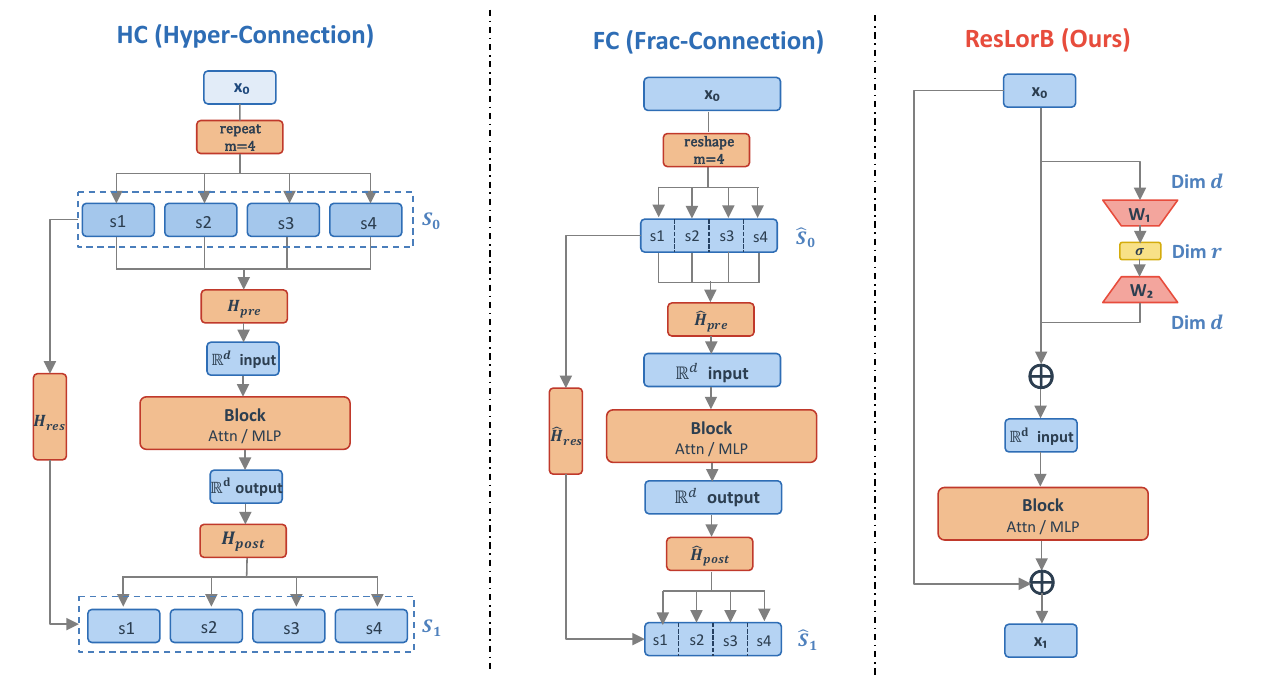}
      \caption{Comparison of three architectures with $m=4$ streams/fractions. Left: HC splits the hidden state into $m$ parallel streams. Middle: FC splits via dimension fractioning. Right: ResLorB enables neuron-level interactions with low-rank branches.}
      \label{fig:arch_comparison}
  \end{figure}

To alleviate the memory overhead of maintaining separate streams in HC, Frac-Connection (FC) mimics this recurrence via a tensor reshaping strategy. Specifically, FC applies a reshape operation to transform the standard hidden state $\mathbf{x}_l \in \mathbb{R}^{d}$ into a fractionated multi-state tensor $\hat{\mathbf{S}}_l \in \mathbb{R}^{n \times (d/n)}$:
\begin{equation}
    \hat{\mathbf{S}}_l = \text{reshape}(\mathbf{x}_l, [n, d/n]),
\end{equation}
where $n$ is the number of fractions. The same recurrence matrices $\hat{\mathbf{H}}^{pre}_l, \hat{\mathbf{H}}^{res}_l \in \mathbb{R}^{n \times n}, \hat{\mathbf{H}}^{post}_l \in \mathbb{R}^{1\times n}$ are then applied along the fraction dimension, i.e.
\begin{equation} \label{eq frac-connection}
    \hat{\mathbf{S}}_{l+1} = \hat{\mathbf{H}}^{res}_l \hat{\mathbf{S}}_l + \text{Diag}\left(\hat{\mathbf{H}}^{post}_l\right)\text{reshape}\left( \mathcal{F}_l\left(\text{reshape}\left(\hat{\mathbf{H}}^{pre}_l \hat{\mathbf{S}}_l, [1, d]\right)\right), [n, d/n]\right),
\end{equation}
which preserves the multi-state recurrence structure of HC under a constrained memory budget. An illustration of the architecture of HC and FC is provided in Fig.~\ref{fig:arch_comparison}.

\section{Our Method}
\label{sec method}
\subsection{From Structured Sparse to Low-Rank Interactions}\label{subsec 4.1}

From an equivalent view of Eq.~(\ref{eq frac-connection}), the FC update can be rewritten directly in the original hidden-state space using a Kronecker-structured formulation:
\begin{equation}
\mathbf{x}_{l+1}
=
(\hat{\mathbf{H}}^{res}_l \otimes \mathbf{I}_{d/n}) \mathbf{x}_l
+
\left(\text{Diag}\left(\hat{\mathbf{H}}^{post}_l\right) \otimes \mathbf{I}_{d/n}\right)
\mathcal{F}_l
\big(
(\hat{\mathbf{H}}^{pre}_l \otimes \mathbf{I}_{d/n}) \mathbf{x}_l
\big),
\end{equation}
where $\otimes \mathbf{I}_{d/n}$ broadcasts the interaction to the full hidden space. This reveals that FC applies a \emph{structured sparse} transformation: $\hat{\mathbf{H}}^{pre}_l \otimes \mathbf{I}_{d/n}$ is a block matrix with scalar-times-identity blocks that fixes which hidden dimensions interact with each other based on the initial partition.

\begin{figure}[tb]
    \centering
    \includegraphics[width=0.49\columnwidth]{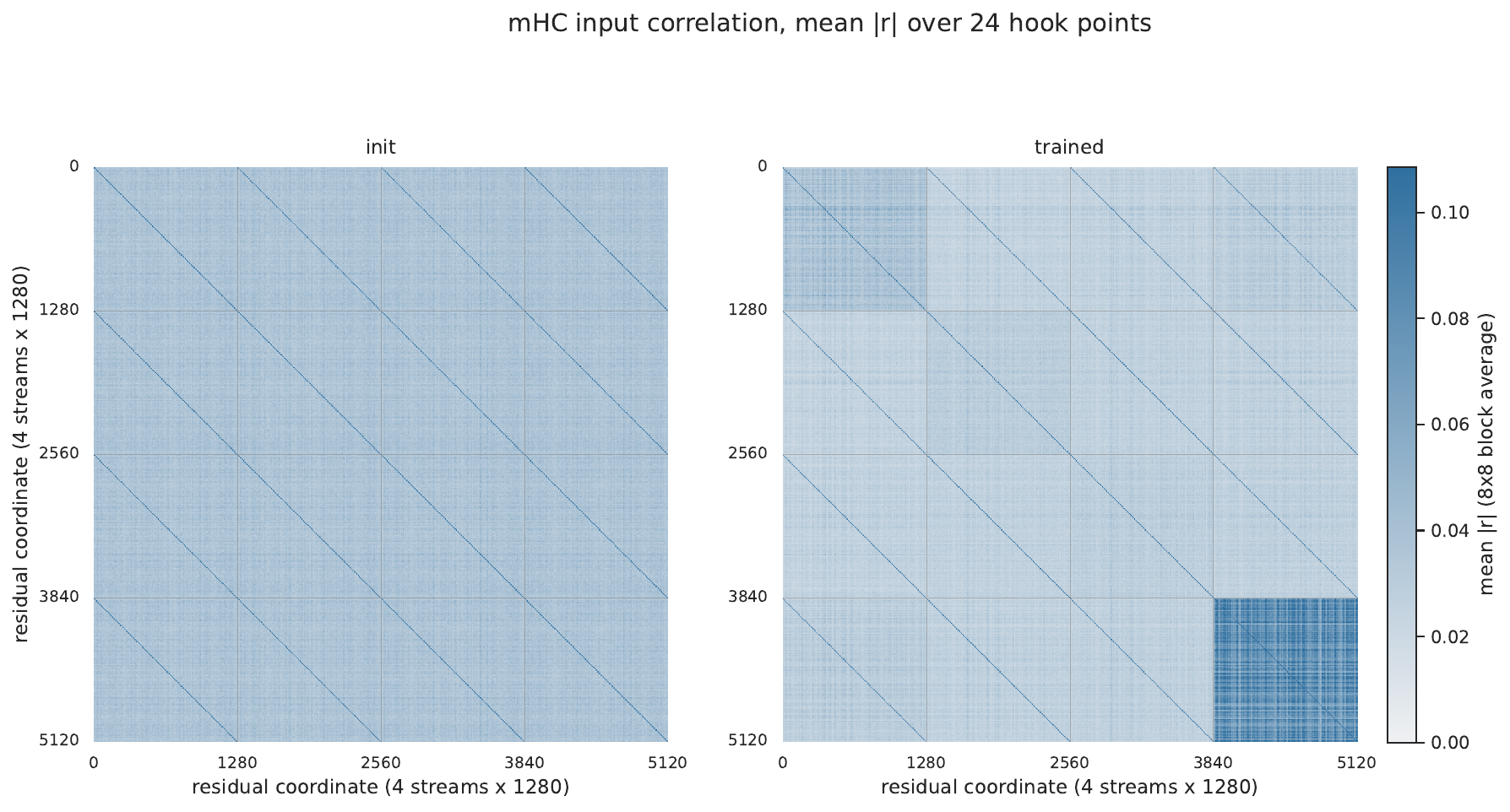}
    \hfill
    \includegraphics[width=0.49\columnwidth]{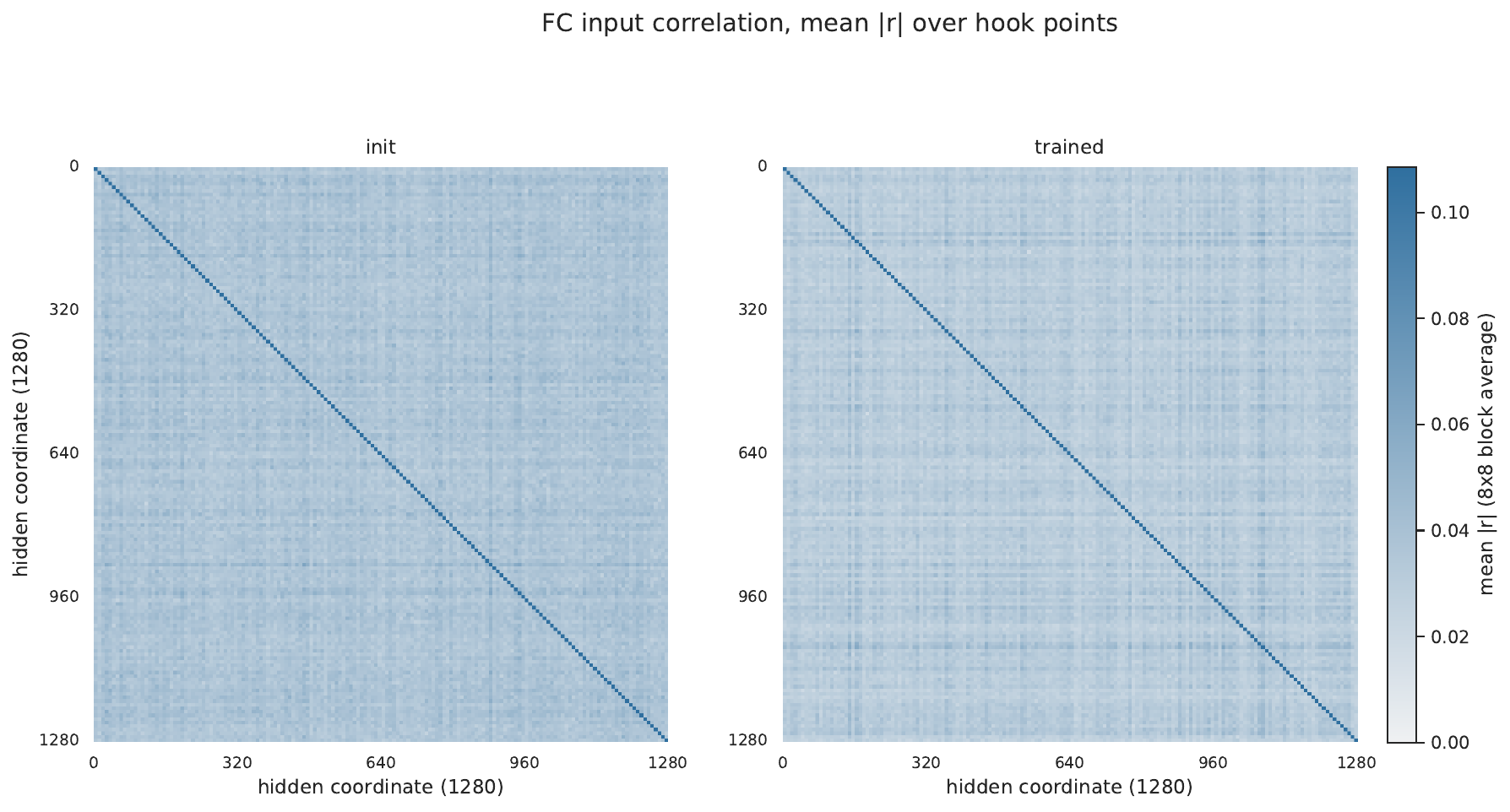}
    \caption{
    Correlation matrices of hidden representations under mHC (left) and FC (right). Within each heatmap, the left panel shows initialization and the right panel shows the trained checkpoint.}
    \label{fig:cor}
    
\end{figure}

To investigate whether FC's predefined interaction
pattern aligns with the dependencies among learned
hidden representations, we hypothesize that the
interaction pattern of a nonlinear module should
be compatible with the statistical dependency
structure of its input representations, allowing
the module to effectively exploit dependencies
among correlated neurons. Based on this hypothesis,
we analyze the correlation structure of hidden
representations under FC and mHC. Specifically, we collect hidden states across all sublayers and compute their average correlation matrices on our trained 3B models (Section~\ref{subsec scaling}). Fig.~\ref{fig:cor} shows the correlation matrices of FC and mHC at initialization and after training. 
Partitioning the correlation matrix into blocks corresponding to pairs of streams, we observe that each block of mHC exhibits a clear diagonal structure, with stronger correlations concentrated along the block-local diagonal, i.e., between neurons that occupy the same local position in different streams, for both the initial and trained checkpoints.In contrast, FC exhibits a more uniform correlation structure beyond the diagonal, with no comparably clear block-diagonal pattern aligned with its predefined interaction groups. More details are provided in Appendix~\ref{app subsec interaction}.  

\begin{figure}[tb]
    \centering
    \begin{minipage}[c]{0.34\columnwidth}
        \centering
        \includegraphics[width=\linewidth]
        {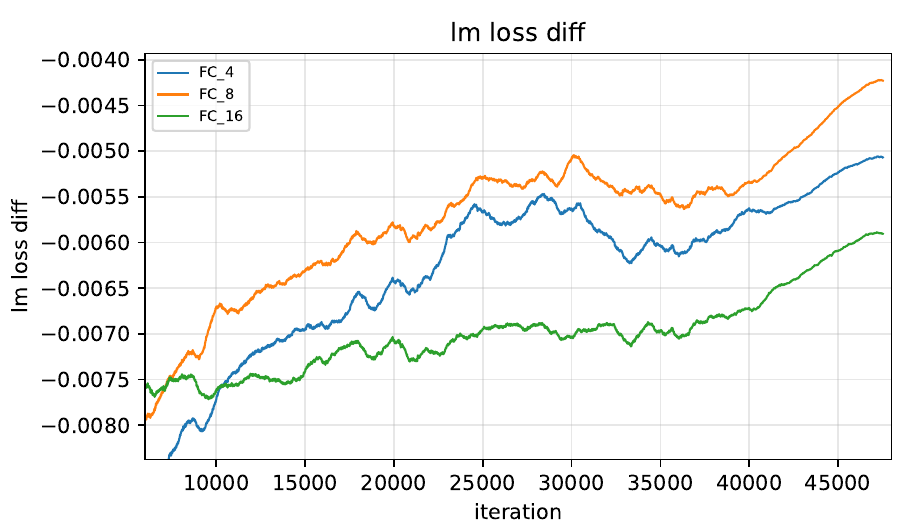}
    \end{minipage}
    \hfill
    \begin{minipage}[c]{0.62\columnwidth}
        \centering
        \includegraphics[width=\linewidth]
        {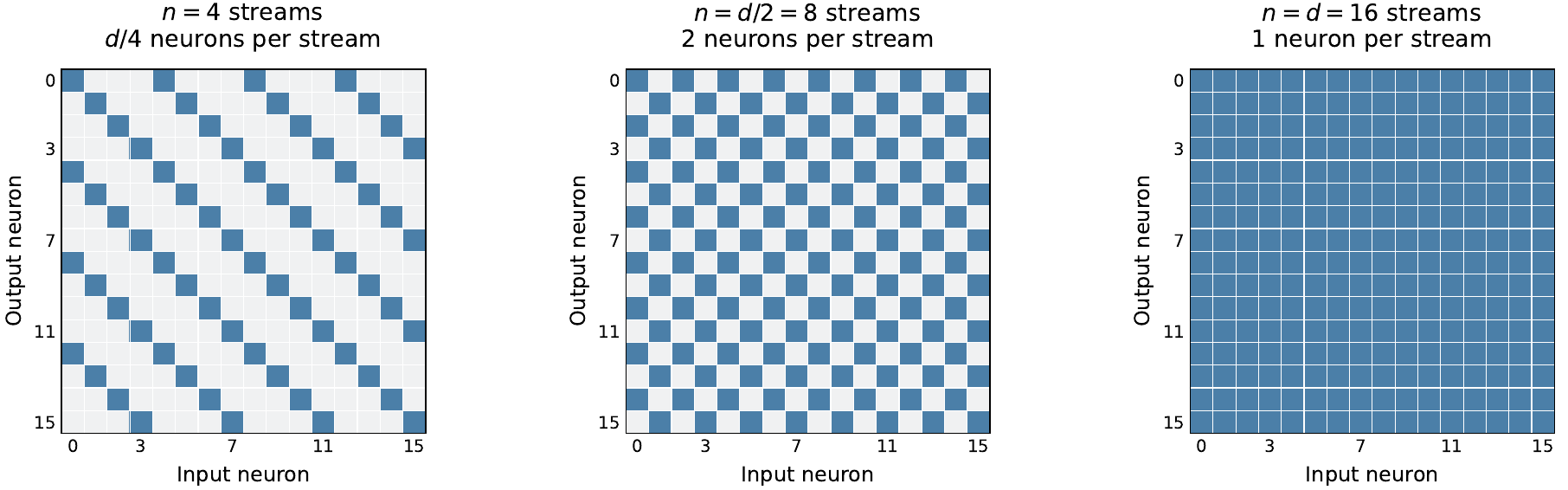}
    \end{minipage}
    \caption{
    (Left) Training LM loss differences relative to the baseline
    for FC with different numbers of streams under Pre-Norm.
    (Right) Illustration of the FC interaction structure as the
    number of streams increases from 4 to $d/2$ and $d$ when $d=16$.
    }
    \label{fig:fc scaling}
\end{figure}

The near-uniform correlation structure in FC suggests that neurons may benefit from interacting with a broader set of neurons beyond their predefined groups. We therefore evaluate FC with 4, 8, and 16 streams
under the Pre-Norm setting. As shown in
Fig.~\ref{fig:fc scaling} (Left), increasing the number
of streams from 4 to 16 yields only marginal
performance gains, while introducing additional
computational costs. This motivates exploring more flexible interaction
patterns beyond FC's predefined interaction groups.

A limiting case of this interaction structure occurs
when the number of FC streams reaches the hidden
dimension $d$. As illustrated in Fig.~\ref{fig:fc scaling} (Right), each neuron then becomes an individual
interaction unit, and the interaction matrix becomes
dense, without predefined group constraints. Motivated by this limiting case, we introduce ResLorB, which uses a nonlinear low-rank parameterization to model flexible neuron-level interactions without explicitly constructing a dense interaction matrix.
The input to each Transformer block is modified as:
\begin{equation}
\tilde{\mathbf{x}}_l = \mathbf{x}_l + \mathbf{W}^2_l \,\sigma(\mathbf{W}^1_l \mathbf{x}_l),
\label{eq:reslorb}
\end{equation}
where $\mathbf{W}^1_l \in \mathbb{R}^{r \times d}$, $\mathbf{W}^2_l \in \mathbb{R}^{d \times r}$, $r < d$, and $\sigma(\cdot) = \mathrm{ReLU}(\cdot)$ by default. We also consider a SwiGLU-based low-rank branch with a matched parameter budget:
\begin{equation*}
\tilde{\mathbf{x}}_l
=
\mathbf{x}_l
+
\mathbf{W}^{down}_l
\left( \left(
\operatorname{SiLU}\left(\mathbf{W}^{gate}_l\mathbf{x}_l\right)\right)
\odot
\left(\mathbf{W}^{up}_l\mathbf{x}_l\right)
\right),
\end{equation*}
where
$\mathbf{W}^{gate}_l,\mathbf{W}^{up}_l\in\mathbb{R}^{r'\times d}$,
$\mathbf{W}^{down}_l\in\mathbb{R}^{d\times r'}$,
and $r'=\lfloor 2r/3\rfloor$ is chosen to match the parameter count of the ReLU branch. The nonlinear activation between the two low-rank projections increases the flexibility of the learned interaction pattern with negligible computational cost. The transformed state $\tilde{\mathbf{x}}_l$ then serves as input to the standard Transformer block \[\mathbf{x}_{l+1} = \mathbf{x}_l + \mathcal{F}_l(\tilde{\mathbf{x}}_l).\]
In total, ResLorB introduces additional $4drL$ parameters, where $L$ is the number of layers.

We place the low-rank branch only at the block input rather than at the block output or at both locations for two reasons. First, the transformed representation is used throughout the block computation and directly benefits from the existing pre-normalization, which helps maintain training stability. Second, using a single pre-block branch introduces fewer additional computation pathways, further favoring stable training. Algorithm~\ref{alg:reslorb} summarizes the forward computation of ResLorB.


\begin{algorithm}[tb]
\caption{ResLorB: nonlinear low-rank branch at the Transformer block input}
\label{alg:reslorb}
\begin{algorithmic}[1]
\Require block input $\mathbf{x}$; rank $r$; nonlinearity type $\tau \in \{\mathrm{ReLU},\mathrm{SwiGLU}\}$
\Ensure transformed block input $\tilde{\mathbf{x}}$
\If{$\tau = \mathrm{ReLU}$}
    \State $\mathbf{h} \gets \mathrm{ReLU}(\mathbf{W}^{1}\mathbf{x})$ \Comment{$\mathbf{W}^{1} \in \mathbb{R}^{r \times d}$}
\Else
    \State $\mathbf{g} \gets \mathbf{W}^{\mathrm{gate}}\mathbf{x}$, \quad $\mathbf{u} \gets \mathbf{W}^{\mathrm{up}}\mathbf{x}$ \Comment{$\mathbf{W}^{\mathrm{gate}},\mathbf{W}^{\mathrm{up}} \in \mathbb{R}^{r' \times d}$, \; $r' = \lfloor 2r/3 \rfloor$}
    \State $\mathbf{h} \gets \mathrm{SiLU}(\mathbf{g}) \odot \mathbf{u}$
\EndIf
\State $\tilde{\mathbf{x}} \gets \mathbf{x} + \mathbf{W}^{2}\mathbf{h}$ \Comment{$\mathbf{W}^{2} \in \mathbb{R}^{d \times r}$ ($\mathbb{R}^{d \times r'}$ for SwiGLU)}
\State \Return $\tilde{\mathbf{x}}$
\end{algorithmic}
\end{algorithm}

\subsection{Theoretical Analysis}
Since the low-rank branch can represent the zero transformation, ResLorB is at least as expressive as the corresponding baseline. To better understand how the low-rank branches improve the representation capability, we provide a theoretical analysis in an in-context learning setting for nonlinear regression, similar to \citet{sun2025role}.
Specifically, let $\mathbf{x}^{(1)},\ldots,\mathbf{x}^{(n+1)}
\sim \text{Unif}(\mathbb{S}^{d-1})$
be i.i.d. samples, and define the nonlinear feature mapping
$g(\mathbf{x})
=\mathbf{x} + (\mathbf{1}^{\top}\mathbf x)^2 \mathbf 1.$
The labels are generated according to
$y^{(i)}
=
\mathbf w^{\top}
g(\mathbf{x}^{(i)}),$
where
$\mathbf w\sim\mathcal N(0,I_d)$
is the task vector sampled independently for each task.
We consider the standard in-context learning input format
\[
\mathbf{Z} =
\begin{pmatrix}
\mathbf{x}^{(1)} & \cdots & \mathbf{x}^{(n)} & \mathbf{x}^{(n+1)} \\
y^{(1)} & \cdots & y^{(n)} & 0
\end{pmatrix},
\]
where the last token corresponds to the query point.
Following prior analyses
\citep{von2023transformers,mahankali2024one},
we consider a single linear attention layer with residual connections as the baseline model. The baseline model $f_0$ and ResLorB $f_1$ can be expressed as
\begin{equation*}
    f_{0}(\mathbf{Z}) = \mathbf{Z} + \frac{1}{n}\,\mathrm{Attn}(\mathbf{Z}),\qquad f_{1}(\mathbf Z)
=
\mathbf Z
+
\frac1n
\mathrm{Attn}
(
\mathbf Z+\mathbf W_2\sigma(\mathbf W_1\mathbf Z+\mathbf b_1\mathbf 1_{n+1}^{\top})
).
\end{equation*}
For the theoretical construction we allow a hidden-layer bias $\mathbf b_1\in\mathbb R^r$ in the ReLU branch, which the two-layer approximation in Lemma~\ref{lemma approximate x2} requires. Algorithm~\ref{alg:reslorb} shows the bias-free branch used in our experiments.
The in-context risk is defined as
\[
R_{\mathbf Z}(f_i)
=
\mathbb E_{\mathbf Z,\mathbf{w}}
\left[
\left(
f_i(\mathbf Z)_{[d+1,n+1]}
+ y^{(n+1)}
\right)^2
\right],
\quad i=0,1 .
\]

The following theorem shows that ResLorB achieves a strictly smaller in-context risk than the baseline model.

\begin{theorem}
\label{thm main}
Consider the above in-context learning setting. Let $n\geq d^{1+\delta}$ and $r\geq d^{\frac{3}{4}+\epsilon}$, where $\delta>0$ and $0<\epsilon<\frac14$ are arbitrary fixed constants; in particular, a sublinear rank $r=d^{\frac34+\epsilon}=o(d)$ suffices. Then it holds that

\[
\inf R_{\mathbf Z}(f_0)
-
\inf R_{\mathbf Z}(f_1)
 = \Omega(d) > 0.
\]
\end{theorem}
The proof is provided in Appendix~\ref{app section theory}. Intuitively, the baseline model can only operate on the original hidden states, whereas ResLorB introduces neuron-level interactions that enable the hidden states to be lifted and refined before attention, leading to improved in-context learning performance.

\begin{figure}[tb]
\centering
\includegraphics[width=1\columnwidth]{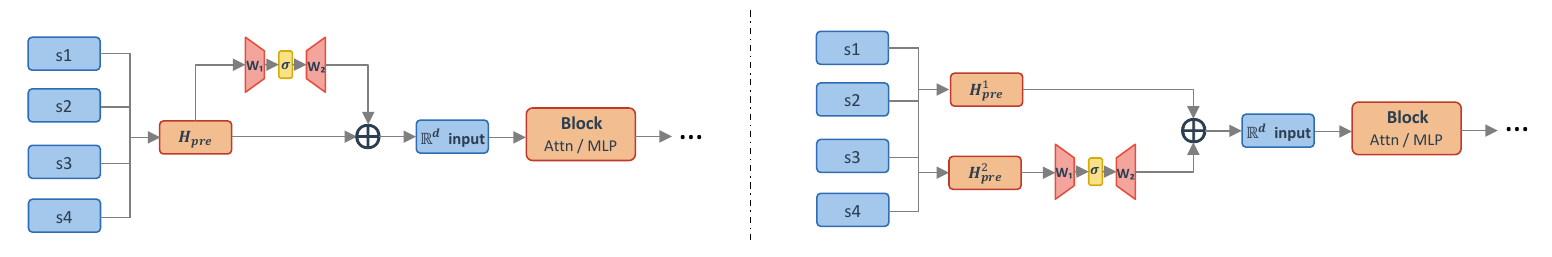}
\caption{
Illustration of ResLorB combined with mHC.
(a) Left: \textit{mHC-ResLorB}: the low-rank branch directly reuses the mHC pre-projection.
(b) Right: \textit{mHC-ResLorB+}: the low-rank branch maintains an independent pre-projection and acts as an additional interactable state. The residual mixing operation parameterized by $H^{res}$ is omitted for simplicity.}
\label{fig:mhc_reslorb}
\end{figure}

\subsection{Extensions}\label{subsec implement}
ResLorB is naturally compatible with both HC/mHC and FC due to its lightweight pre-block design.
Since the HC/mHC projection already produces the block input, the ResLorB branch can be directly inserted after $\mathbf{H}^{pre}_l\mathbf{S}_l$, yielding a straightforward combined formulation as illustrated in Fig.~\ref{fig:mhc_reslorb}(a): 
\begin{equation} \label{eq direct combine}
\tilde{\mathbf{x}}_l = \mathbf{H}^{pre}_l\mathbf{S}_l + \mathbf{W}^2_l \sigma(\mathbf{W}^1_l \mathbf{H}^{pre}_l\mathbf{S}_l).
\end{equation}
We refer to this direct combination as \textit{mHC-ResLorB}. The resulting $\tilde{\mathbf{x}}_l$ is then processed by the standard Transformer block. ResLorB can be combined with FC in the same manner.

Beyond direct compatibility, the low-rank branch can serve as an additional interactable state within multi-state frameworks. Taking mHC as an example, instead of reusing the same HC projection between the residual path and the low-rank branch, we allow the branch to maintain an independent interaction projection, i.e., 
\begin{equation} \label{eq finer-grained combine}
\tilde{\mathbf{x}}_l =
\mathbf{H}^{pre,1}_{l}\mathbf{S}_l
+
\mathbf{W}_l^2 \sigma(\mathbf{W}_l^1 \mathbf{H}^{pre,2}_l\mathbf{S}_l),
\end{equation}
where $\mathbf{H}^{pre,2}_l$ follows the same parameterization scheme as $\mathbf{H}^{pre,1}_l$ but is instantiated independently. As illustrated in Fig.~\ref{fig:mhc_reslorb}(b), we refer to this finer-grained variant as \textit{mHC-ResLorB+}. This design allows the low-rank branch to interact with the multi-state representation through an independent projection, introducing richer interaction patterns with only negligible additional overhead.

\section{Experiments} \label{sec experiments}
\paragraph{Overview}
We evaluate ResLorB across a range of architectures and training scales.
We first conduct experiments on LLaMA-series models to compare ResLorB with existing intra-state methods in Section~\ref{subsec exp llama}.
We then scale up to a DeepSeek-V3-style 3B model trained with 200B tokens~\citep{xie2025mhc}, where we evaluate ResLorB under both Pre-Norm and Sandwich-Norm settings and investigate its compatibility with mHC and FC in Section~\ref{subsec scaling}.
The same section evaluates mHC-ResLorB on a 9B model trained with 450B tokens. 
Section~\ref{subsec efficiency analysis} evaluates the training and inference overhead of ResLorB. Section~\ref{subsec branch analysis} analyzes the magnitude and directional effects of the low-rank branch, while Section~\ref{subsec ablation} studies key design choices and alternative designs. Additional analyses, ablations, and training statistics are provided in Appendix~\ref{app sec additional exps}.


\paragraph{Setup}
For LLaMA experiments, we consider model scales ranging from 60M to 350M parameters.
All models are trained on the C4 dataset~\citep{raffel2020exploring} with the AdamW optimizer~\citep{DBLP:conf/iclr/LoshchilovH19} for approximately one epoch following the Chinchilla scaling law~\citep{hoffmann2022training} on 8 NVIDIA RTX 4090 GPUs with bfloat16 mixed precision.
For scaling experiments, we train the DeepSeek-V3-style 3B model on 200B tokens with AdamW using 64 NVIDIA A800 GPUs, and train the 9B model on 450B tokens with the Kimi-style Muon optimizer using 32 NVIDIA H200 GPUs for the mHC-ResLorB evaluation.
Pretrained checkpoints are evaluated on downstream benchmarks including BBH \citep{suzgun2023challenging}, DROP \citep{dua2019drop}, HellaSwag \citep{DBLP:conf/acl/ZellersHBFC19}, MMLU \citep{DBLP:conf/iclr/HendrycksBBZMSS21}, PIQA \citep{DBLP:conf/aaai/BiskZLGC20}, TriviaQA \citep{joshi2017triviaqa}, and ARC-Challenge \citep{clark2018think}, among others.
More details are provided in Appendix~\ref{sec:exp-details}.

\subsection{Results on LLaMA Models} \label{subsec exp llama}
We first evaluate ResLorB on LLaMA-style Transformer models with Pre-Norm, ranging from 60M to 350M parameters. We compare against the standard baseline and representative intra-state methods: LAUREL~\citep{DBLP:conf/icml/MenghaniKK25}, Frac-Connection (FC)~\citep{zhu2025frac}, and NOBLE~\citep{smith2026noble}. We carefully tune FC and implement it following an mHC-style formulation (see Appendix~\ref{app subsec implementation}). For ResLorB, we use bottleneck ranks of 64 or 48 depending on the model size, resulting in only approximately 1--2\% additional parameters. Unless otherwise stated, each LLaMA configuration is trained with three random seeds (42, 43, and 44), and we report the mean and standard deviation of the final validation loss.

Table~\ref{tab:llama} shows that, compared with both the standard Transformer and LAUREL, ResLorB consistently improves validation loss across all model scales under similar parameter overhead, demonstrating the effectiveness of the proposed pre-block low-rank branch. Moreover, ResLorB matches or outperforms NOBLE with far fewer additional parameters (1--2\% vs. 6--8\%), highlighting its superior parameter efficiency. Compared with FC, ResLorB obtains comparable loss at 60M and lower loss at 130M and 350M, using slightly more additional parameters. The relative advantage over FC increases with model scale, a trend that is more evident in the DeepSeek experiments in the following subsection.

\begin{table}[tb]
\centering
\small
\setlength{\tabcolsep}{4.5pt}
\caption{Validation loss of different intra-state methods on LLaMA models trained on C4. Each entry is the mean $\pm$ standard deviation over three random seeds. The numbers in parentheses denote additional parameter overhead.}
\label{tab:llama}

\begin{tabular}{@{}lccccc@{}}
\toprule
\textbf{Model} & \textbf{Baseline} & \textbf{LAUREL} & \textbf{FC} & \textbf{NOBLE} & \textbf{ResLorB} \\
\midrule
60M  & 3.358$\pm$0.000 & \shortstack{3.358$\pm$0.003\\(+1.35\%)} & \shortstack{\textbf{3.335}$\pm$0.003\\(+0.30\%)} & \shortstack{3.338$\pm$0.006\\(+6.70\%)} & \shortstack{3.337$\pm$0.006\\(+1.80\%)} \\
\midrule
130M & 3.129$\pm$0.004 & \shortstack{3.130$\pm$0.002\\(+1.32\%)} & \shortstack{3.116$\pm$0.003\\(+0.59\%)} & \shortstack{3.125$\pm$0.014\\(+6.42\%)} & \shortstack{\textbf{3.104}$\pm$0.009\\(+1.32\%)} \\
\midrule
350M & 2.867$\pm$0.002 & \shortstack{2.902$\pm$0.002\\(+1.71\%)} & \shortstack{2.863$\pm$0.001\\(+0.28\%)} & \shortstack{2.848$\pm$0.002\\(+8.33\%)} & \shortstack{\textbf{2.847}$\pm$0.011\\(+1.71\%)} \\
\bottomrule
\end{tabular}

\end{table}

\subsection{Results on DeepSeek-V3-Style Models} \label{subsec scaling}
\paragraph{3B Scaling}

To evaluate scalability, we conduct experiments on a DeepSeek-V3-style 3B model \citep{xie2025mhc} trained on 200B tokens under both Pre-Norm and Sandwich-Norm settings. We also incorporate the nonlinear low-rank branch into the MTP (Multi-Token Prediction) module.

\begin{figure*}[tb]
\centering
\begin{minipage}{0.49\textwidth}
\centering
\includegraphics[width=\columnwidth]{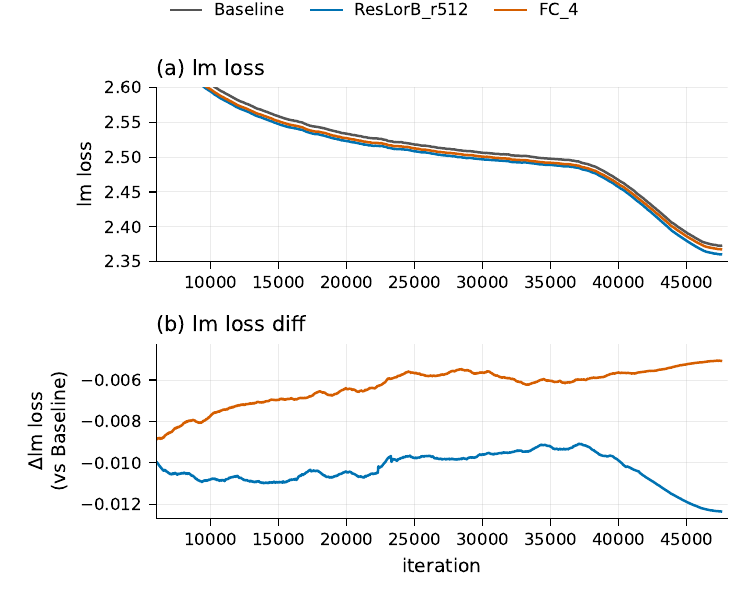}
\caption*{(a) Pre-Norm}
\end{minipage}
\hfill
\begin{minipage}{0.49\textwidth}
\centering
\includegraphics[width=\columnwidth]{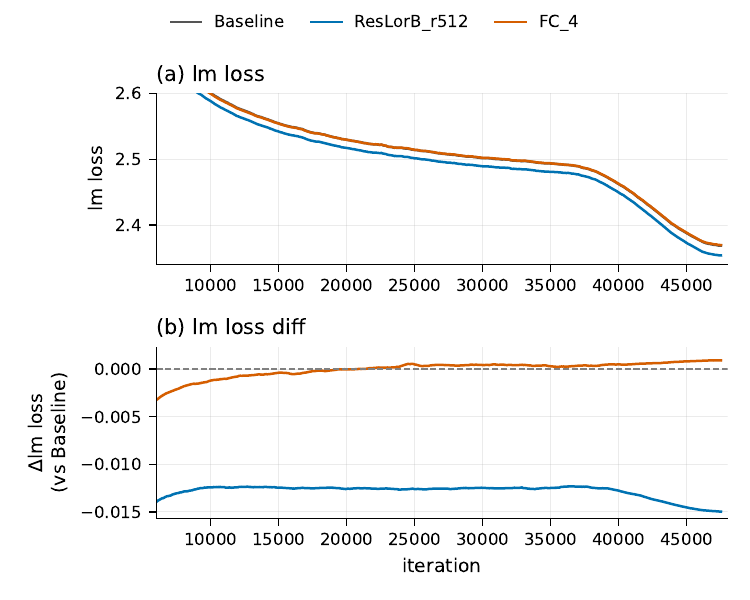}
\caption*{(b) Sandwich-Norm}
\end{minipage}
\caption{
Training LM loss and loss difference of ResLorB on the DeepSeek-V3-style 3B model under Pre-Norm and Sandwich-Norm.
}
\label{fig:scaling}

\vspace{0.8em}

\captionsetup{type=table}
\caption{Downstream performance (\%) of vanilla baseline and ResLorB 3B models. Higher is better.}
\label{tab:baseline_downstream}
\resizebox{\columnwidth}{!}{
\begin{tabular}{llcccccccc}
\toprule
\textbf{Norm} & \textbf{Method} & \textbf{BBH} & \textbf{DROP} & \textbf{HellaSwag} & \textbf{MMLU} & \textbf{PIQA} & \textbf{TriviaQA} & \textbf{ARC-C} & \textbf{AVG.} \\
\midrule
\multirow{2}{*}{Pre-Norm}
& Baseline & \textbf{26.91} & 15.16 & 63.13 & 25.00 & \textbf{75.41} & 35.05 & 38.14 & 39.83 \\
& ResLorB & 26.02 & \textbf{17.81} & \textbf{63.60} & \textbf{26.04} & 74.65 & \textbf{37.10} & \textbf{40.78} & \textbf{40.86} \\
\midrule
\multirow{2}{*}{Sandwich-Norm}
& Baseline & 26.08 & 13.33 & 62.75 & \textbf{27.98} & \textbf{74.76} & 35.43 & 37.88 & 39.74 \\
& ResLorB & \textbf{27.18} & \textbf{15.22} & \textbf{64.04} & 27.38 & 73.99 & \textbf{36.71} & \textbf{40.27} & \textbf{40.68} \\
\bottomrule
\end{tabular}
}
\end{figure*}

Fig.~\ref{fig:scaling} shows the training dynamics throughout pretraining. Under both normalization schemes, ResLorB consistently achieves lower training loss than both the standard baseline and FC. Moreover, the performance gap continues to widen during the learning-rate annealing stage, suggesting that the improvements remain non-saturating as optimization proceeds. The corresponding
validation-loss and MTP-1 loss curves are provided in
Appendix~\ref{app subsec supplementary 3b}, showing
similar trends. We also evaluate the pretrained checkpoints
on downstream benchmarks. The results, reported in
Table~\ref{tab:baseline_downstream}, show that 
ResLorB achieves
higher average downstream performance under both
settings, with improvements of 1.03 and 0.94
percentage points, respectively.

We further investigate the compatibility of ResLorB with FC and mHC. We evaluate FC-based combinations
under Pre-Norm, where FC exhibits larger gains
(Fig.~\ref{fig:scaling}), and mHC-based combinations
under Sandwich-Norm, where mHC provides a stronger
baseline for assessing complementary improvements. We also include the FC-ResLorB+ and mHC-ResLorB+
variants defined in Eq.~(\ref{eq finer-grained combine}).

\begin{figure*}[tb]
\centering
\begin{minipage}{0.49\textwidth}
\centering
\includegraphics[width=\columnwidth]{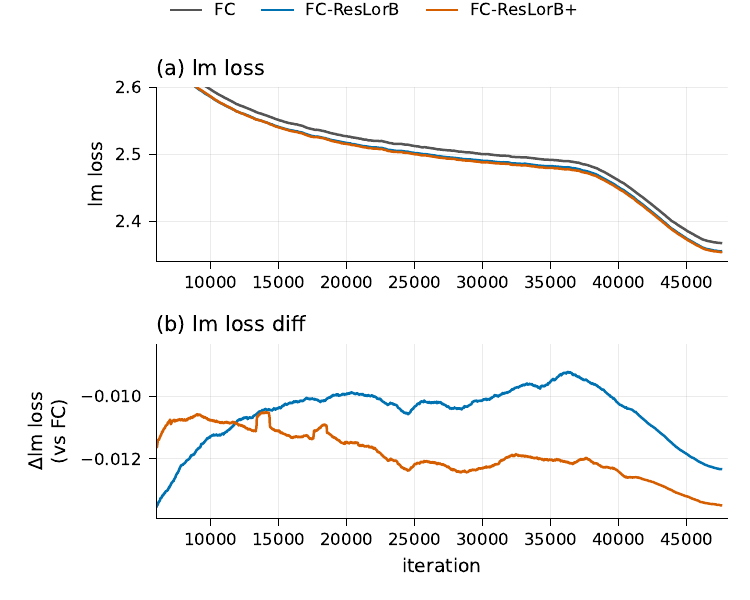}
\caption*{(a) Pre-Norm: FC}
\end{minipage}
\hfill
\begin{minipage}{0.49\textwidth}
\centering
\includegraphics[width=\columnwidth]{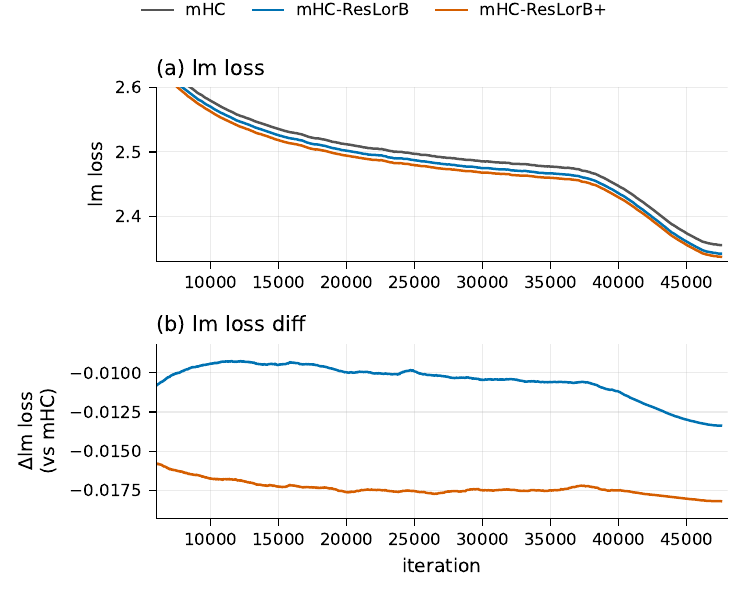}
\caption*{(b) Sandwich-Norm: mHC}
\end{minipage}

\caption{
Training dynamics of ResLorB combined with existing multi-state architectures.
(a) Pre-Norm with FC and (b) Sandwich-Norm with mHC.
Each panel reports the training LM loss and its difference from the corresponding baseline, comparing the baseline, the shared-projection formulation (FC/mHC-ResLorB), and the independent-projection formulation (FC/mHC-ResLorB+).
}
\label{fig:combined}

\vspace{0.8em}

\captionsetup{type=table}
\caption{Downstream performance (\%) of ResLorB combined
with FC and mHC on the DeepSeek-V3-style 3B model.
Higher is better.}
\label{tab:combined_downstream}
\small
\setlength{\tabcolsep}{4pt}
\begin{tabular}{llcccccccc}
\toprule
\textbf{Norm} & \textbf{Method} & \textbf{BBH} & \textbf{DROP} &
\textbf{HellaSwag} & \textbf{MMLU} & \textbf{PIQA} &
\textbf{TriviaQA} & \textbf{ARC-C} & \textbf{AVG.} \\
\midrule
\multirow{3}{*}{Pre-Norm}
& FC & 25.73 & 17.25 & 63.05 & 25.20 & 74.81 & 35.36 & 39.16 & 40.08 \\
& FC-ResLorB & 25.36 & \textbf{17.36} & 64.02 & \textbf{27.31} & \textbf{75.68} & \textbf{37.02} & 39.51 & 40.89 \\
& FC-ResLorB+ & \textbf{27.29} & 17.09 & \textbf{64.22} & 26.48 & 74.54 & 35.80 & \textbf{41.13} & \textbf{40.94} \\
\midrule
\multirow{3}{*}{Sandwich-Norm}
& mHC & 27.02 & 15.74 & 63.59 & 25.99 & 74.48 & 36.74 & 36.35 & 39.99 \\
& mHC-ResLorB & \textbf{28.94} & 14.33 & 64.56 & \textbf{26.57} & \textbf{75.24} & \textbf{38.34} & 37.88 & 40.84 \\
& mHC-ResLorB+ & 27.37 & \textbf{15.79} & \textbf{64.76} & 25.94 & 74.48 & 38.06 & \textbf{41.81} & \textbf{41.17} \\
\bottomrule
\end{tabular}
\end{figure*}

Fig.~\ref{fig:combined} presents the training dynamics of these combined models.
Both FC-ResLorB and FC-ResLorB+
improve upon FC under Pre-Norm, while mHC-ResLorB and
mHC-ResLorB+ further improve upon mHC under
Sandwich-Norm. In particular, FC-ResLorB reduces the training loss
by 0.012 relative to FC, while mHC-ResLorB achieves
a reduction of 0.013 relative to mHC. These reductions are comparable to the training loss
improvement of standalone ResLorB over the standard
baseline, suggesting that its gains are largely
preserved when combined with these architectures. 
We evaluate these combined architectures on
downstream benchmarks, with results reported in
Table~\ref{tab:combined_downstream}. All four ResLorB-based
variants improve the average benchmark score over
their respective baselines, with gains ranging from
0.81 to 1.18 percentage points. These results further confirm the compatibility of
ResLorB with existing architectures and its effectiveness in improving performance.

\paragraph{9B Scaling}

To further evaluate the scalability of ResLorB, we conduct experiments on a larger DeepSeek-V3-style 9B model trained with 450B tokens. Due to computational constraints, we focus on the combination of ResLorB with mHC and compare it against the mHC baseline. We fix the residual interaction matrix $\mathbf{H}^{res}$ in mHC to the identity matrix and adopt the Sandwich-Norm setting. For ResLorB, we employ a SwiGLU activation function in the low-rank branch and set the rank to 768, resulting in only approximately 1\% additional parameters. More experimental details are provided in
Appendix~\ref{app subsec dpsk 3b}.

As shown in Fig.~\ref{fig:9b}, mHC-ResLorB consistently achieves lower training LM loss and MTP-1 loss than
the mHC baseline throughout pretraining. By the end
of training, it reduces the training LM loss by 0.011 and the MTP-1 loss by approximately 0.02 relative to
mHC. These results demonstrate that the training benefits
of ResLorB persist at the 9B scale.

We also evaluate the pretrained models on downstream benchmarks at the end of training.
As shown in Table~\ref{tab:9b_downstream}, mHC-ResLorB improves the average performance from 44.08 to 46.08 across the ten benchmarks. ResLorB improves performance on 9 out of the 10 benchmarks, with particularly clear gains on MBPP, GSM8K, and MATH.
These downstream results further show that the improvements observed in training loss translate into consistent gains across a diverse set of language understanding, reasoning, and code-generation tasks.

\begin{figure}[tb]
\centering

\begin{minipage}{0.9\columnwidth}
\centering
\includegraphics[width=\columnwidth]{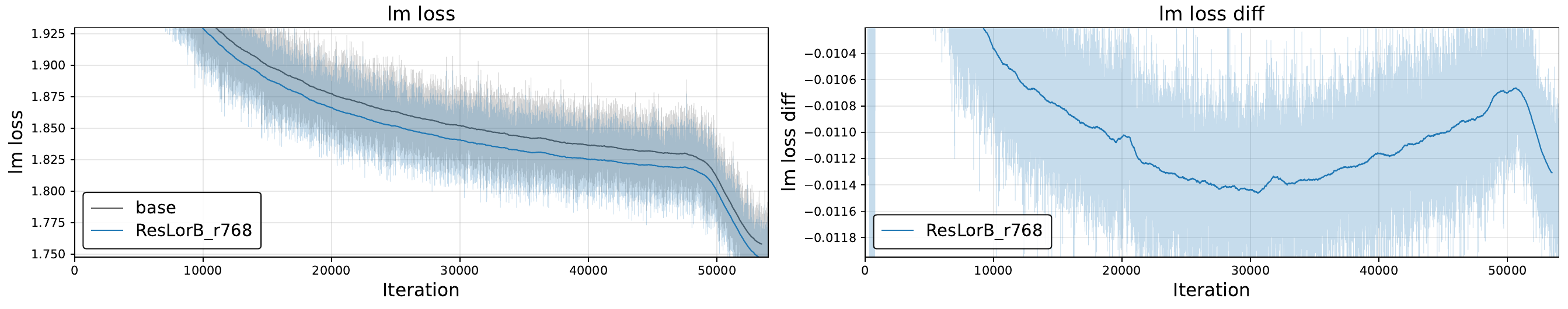}
\caption*{(a) Training LM loss and loss difference}
\end{minipage}

\vspace{0.5em}

\begin{minipage}{0.9\columnwidth}
\centering
\includegraphics[width=\columnwidth]{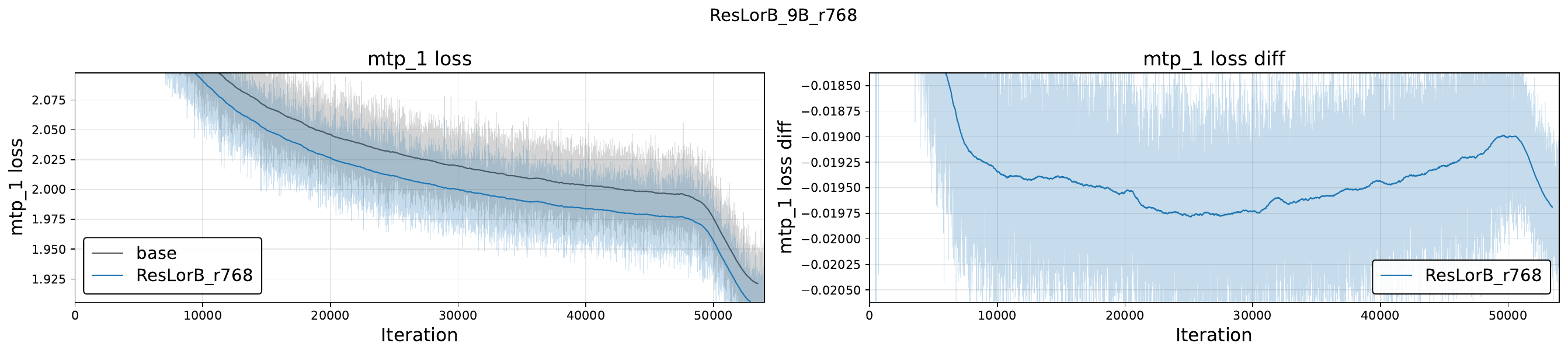}
\caption*{(b) MTP-1 loss and loss difference}
\end{minipage}

\caption{
Training dynamics of mHC-ResLorB and mHC on the DeepSeek-V3-style 9B model trained with 450B tokens.
Each subfigure contains the original loss curves (left) and the corresponding loss difference relative to the mHC baseline (right).
mHC-ResLorB consistently achieves lower LM loss and MTP-1 loss throughout training.
}
\label{fig:9b}

\vspace{0.8em}

\captionsetup{type=table}
\caption{Accuracy (\%) comparison between mHC and mHC-ResLorB on the 9B 4k evaluation.}
\label{tab:9b_downstream}
\small
\setlength{\tabcolsep}{4.2pt}
\renewcommand{\arraystretch}{1.08}
\resizebox{\columnwidth}{!}{%
\begin{tabular}{lrrrrrrrrrrr}
\toprule
 & \textbf{Trivia} & \textbf{MBPP} & \textbf{HellaS.} & \textbf{LAMB.} & \textbf{DROP}
 & \textbf{ARC-C} & \textbf{GSM8K} & \textbf{MMLU} & \textbf{MATH} & \textbf{BBH} & \textbf{Avg.} \\
\midrule
mHC
 & 51.71 & 42.00 & 72.42 & 72.39 & 23.43
 & \textbf{48.98} & 26.76 & 49.34 & 13.78 & 39.99 & 44.08 \\
mHC-ResLorB
 & \textbf{52.74} & \textbf{46.00} & \textbf{73.79} & \textbf{72.66} & \textbf{26.17}
 & 48.63 & \textbf{30.25} & \textbf{52.11} & \textbf{16.18} & \textbf{42.25} & \textbf{46.08} \\
\bottomrule
\end{tabular}}
\end{figure}

\subsection{Efficiency Analysis} \label{subsec efficiency analysis}
\paragraph{Training Overhead}

We summarize the training overhead introduced by ResLorB on the DeepSeek-V3-style 3B model under the Sandwich-Norm setting in
Table~\ref{tab:overhead}.
The measurements are obtained under the same training configuration (64 A800 GPUs, EP=8, TP=PP=CP=1, global batch size of 1024, and sequence length of 4096). ResLorB introduces only approximately 1\% and 4\% additional total and activated parameters, respectively. Without any specialized kernels optimized for ResLorB, the additional low-rank computation results in approximately 3\% reduction in training throughput and a small increase in maximum allocated GPU memory.

\begin{table}[tb]
\centering
\caption{
Training overhead of ResLorB on the DeepSeek-V3-style 3B model under the Sandwich-Norm setting.
Total and activated parameters include the parameters of MTP layers.
}
\label{tab:overhead}
\begin{tabular}{lcccc}
\toprule
\textbf{Method}
& \textbf{Total Params}
& \textbf{Activated Params}
& \textbf{TFLOP/s/GPU}
& \textbf{Max Allocated Memory}
\\
\midrule
Baseline
& 3.18B
& 0.79B
& 57.7
& 44.54 GB
\\
ResLorB
& 3.21B
& 0.82B
& 56.0
& 46.09 GB
\\
\bottomrule
\end{tabular}
\end{table}

\paragraph{Inference Overhead}
We further evaluate the inference overhead of mHC-ResLorB on the DeepSeek-V3-style 3B and 9B models under the Sandwich-Norm setting. Both models use the SwiGLU branch, matching the 9B configuration while maintaining the same parameter budget as the default ReLU branch. Measurements are conducted on a single 8-GPU H200 node with EP=8 and TP=PP=CP=1. The results are summarized in Table~\ref{tab:inference}.

Since prefill is compute-bound, we use the training step as a proxy; ResLorB increases the per-iteration time by 3.8\% on 9B and 4.3\% on 3B. For decoding, we focus on the GPU-bound regime. The overhead ranges from 0.9\% to 4.4\% on 9B and from 2.5\% to 5.1\% on 3B, with the smallest overhead observed at the largest batch size. Note that the low-rank branch does not introduce additional KV states and thus incurs no extra KV-cache overhead. Overall, ResLorB provides an effective improvement with limited computational and memory overhead.

\begin{table}[tb]
\centering
\caption{Prefill and decode overhead. Prefill entries report per-iteration training time (ms), used as a compute-bound proxy; decode entries report forward-only latency (ms) at sequence length 1. $\Delta$ is relative to the corresponding baseline.}
\label{tab:inference}
\begin{tabular}{llrrr}
\toprule
\textbf{Model} & \textbf{Phase} & \textbf{Baseline} & \textbf{+ResLorB} & \textbf{$\Delta$} \\
\midrule
\multirow{4}{*}{9B}
& Prefill (iter.)        & 60396.9 & 62697.0 & +3.8\% \\
& Decode (batch 8192)    & 165.7   & 173.0   & +4.4\% \\
& Decode (batch 16384)   & 333.4   & 336.3   & +0.9\% \\
& Decode (batch 32768)   & 753.9   & 760.7   & +0.9\% \\
\midrule
\multirow{4}{*}{3B}
& Prefill (iter.)        & 15536.8 & 16211.3 & +4.3\% \\
& Decode (batch 8192)    & 80.7    & 83.1    & +3.1\% \\
& Decode (batch 16384)   & 137.5   & 144.5   & +5.1\% \\
& Decode (batch 32768)   & 322.0   & 330.1   & +2.5\% \\
\bottomrule
\end{tabular}
\end{table}


\subsection{Branch Analysis}
\label{subsec branch analysis}

\paragraph{Branch Magnitude}

\begin{figure}[tb]
\centering
\includegraphics[width=0.9\columnwidth]{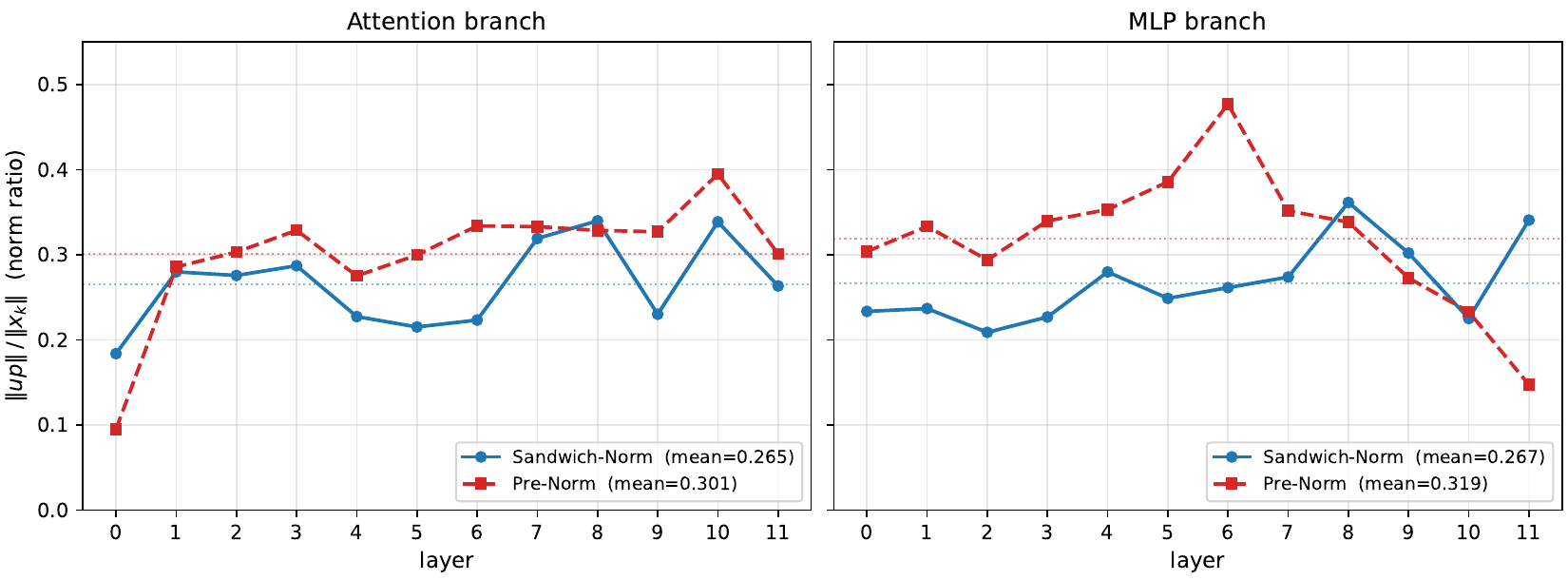}
\caption{
Norm ratio of the low-rank branch relative to the original residual representation at the final checkpoint.
The left and right panels correspond to the attention and MLP branches, respectively, with separate curves for Pre-Norm and Sandwich-Norm.
}
\label{fig:norm_ratio}
\end{figure}

We first examine the magnitude of the low-rank branch relative to the original residual representation. All experiments in this section are conducted on the 3B Sandwich-Norm model at final iteration.
Fig.~\ref{fig:norm_ratio} reports the norm ratio of the low-rank branch for both the attention and MLP sublayers under Pre-Norm and Sandwich-Norm settings at the final checkpoint. The ratio remains relatively stable across layers, staying at roughly 25--30\% under both normalization schemes, indicating that the branch maintains a non-negligible contribution to the residual stream.

\begin{figure}[tb]
    \centering
    \begin{minipage}[t]{0.43\columnwidth}
        \vspace{0pt}
        \centering
        \includegraphics[width=\columnwidth]
        {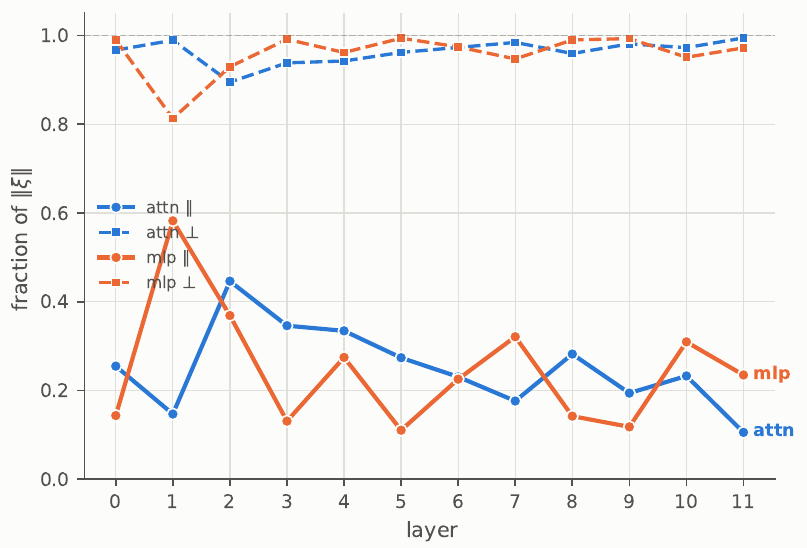}
        \caption{
        Pooled norm fractions of the branch output
        $\boldsymbol{\xi}$ parallel and orthogonal to
        the block input.
        Solid and dashed curves denote the parallel
        and orthogonal components, respectively.
        }
        \label{fig:xi_decomposition}
    \end{minipage}
    \hfill
    \begin{minipage}[t]{0.47\columnwidth}
        \vspace{0pt}
        \centering
        \captionsetup{type=table}
        \caption{
        Loss under inference-time substitution of the
        branch output on the 3B Sandwich-Norm model
        at iteration 60k, over 65{,}536 held-out tokens.
        Each row replaces $\boldsymbol{\xi}$ in all
        layers and sublayers, with $\Delta$ measured
        relative to the unmodified model.
        }
        \label{tab:xi substitution}
        \begin{tabular}{lrr}
            \toprule
            \textbf{Setting} & \textbf{Loss} & \textbf{$\Delta$} \\
            \midrule
            Full ($\boldsymbol{\xi}$) & 1.6378 & -- \\
            $\boldsymbol{\xi}\to\boldsymbol{\xi}_{\perp}$
                & 1.6495 & +0.0117 \\
            $\boldsymbol{\xi}\to\boldsymbol{\xi}_{\parallel}$
                & 3.3198 & +1.682 \\
            No branch ($\boldsymbol{\xi}=\mathbf{0}$)
                & 3.3238 & +1.686 \\
            \bottomrule
        \end{tabular}
    \end{minipage}
\end{figure}

\paragraph{Directional Decomposition}
The branch can modify the residual representation
along its original direction or introduce changes
in orthogonal directions. To examine the relative
contributions of these two effects, we decompose
the branch output $\boldsymbol{\xi}$ at each token
into components parallel and orthogonal to the
corresponding block input $\mathbf{x}$:
\begin{equation}
\boldsymbol{\xi}_{\parallel}
=
\frac{\mathbf{x}^{\top}\boldsymbol{\xi}}
{\|\mathbf{x}\|_2^2}\mathbf{x},
\qquad
\boldsymbol{\xi}_{\perp}
=
\boldsymbol{\xi}-\boldsymbol{\xi}_{\parallel}.
\end{equation}
Fig.~\ref{fig:xi_decomposition} reports the pooled norm fractions of the two components across layers. The parallel component accounts for 0.11--0.45 of the branch norm in attention and 0.11--0.58 in MLP, indicating that the branch also makes scale-related
adjustments. The orthogonal component accounts for 0.90--0.99 and 0.81--0.99, respectively, showing that the
branch output is mainly dominated by changes in
directions orthogonal to the original representation.

We further examine the contributions of these two
components to model performance by evaluating the
pretrained checkpoint after replacing the branch
output with either component in all layers and
sublayers.
As shown in Table~\ref{tab:xi substitution}, retaining only the orthogonal component increases the loss by just 0.0117, whereas retaining only the parallel component increases it by 1.682, nearly matching the 1.686 increase caused by removing the branch entirely. This suggests
that the performance benefit of the branch comes
primarily from modifying the residual
representation along orthogonal directions,
rather than from scale-related adjustments.

\begin{figure}[tb]
    \centering
    \begin{minipage}[t]{0.43\columnwidth}
        \vspace{0pt}
        \centering
        \includegraphics[width=\columnwidth]
        {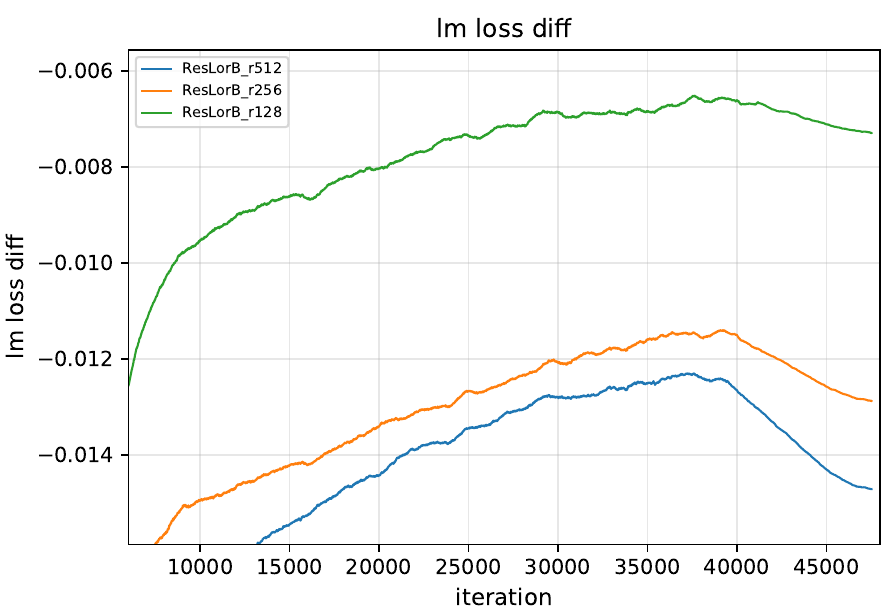}
        \caption{Rank scaling of ResLorB.}
        \label{fig:rank_scaling}
    \end{minipage}
    \hfill
    \begin{minipage}[t]{0.47\columnwidth}
        \vspace{0pt}
        \centering
        \captionsetup{type=table}
        \caption{Ablation of low-rank branch design choices on the 3B model under Sandwich-Norm.}
        \label{tab:branch_design}
        \begin{tabular}{lc}
            \toprule
            \textbf{Configuration} & \textbf{Val. Loss} \\
            \midrule
            Identity (Linear)  & 2.347 \\
            SwiGLU             & 2.333 \\
            \midrule
            Post-Block (ReLU) & 2.339 \\
            Pre- \& Post-Block (ReLU, $r/2$) & 2.334 \\
            \midrule
            ResLorB (ReLU, Pre-Block) & 2.333 \\
            \bottomrule
        \end{tabular}
    \end{minipage}
\end{figure}


\subsection{Ablation Studies}
\label{subsec ablation}
We conduct all ablations in this section on the DeepSeek-V3-style 3B model.

\paragraph{Rank Scaling}

We first study the effect of the bottleneck rank $r$ that controls the capacity of the low-rank branch.
Starting from the default setting of $r=512$, we compare smaller ranks of $r=256$ and $r=128$.
As shown in Fig.~\ref{fig:rank_scaling}, reducing the rank to $256$ results in only marginal performance degradation, indicating that ResLorB can achieve a favorable performance-efficiency trade-off with a smaller bottleneck dimension.
However, further reducing the rank to $128$ leads to a larger performance gap, although it still consistently outperforms the baseline.
These results suggest that although ResLorB remains effective with compact low-rank branches, sufficient rank capacity is still beneficial for capturing richer feature interactions.

\paragraph{Low-Rank Branch Design}

We further investigate the design choices of the low-rank branch, including the activation function and branch placement. 
Specifically, we compare identity (linear), ReLU, and SwiGLU activations, as well as different low-rank branch locations, including pre-block, post-block, and pre- and post-block placements under the Sandwich-Norm setting.

Table~\ref{tab:branch_design} shows that both nonlinearity and branch placement are important for ResLorB.
The linear branch performs worse than nonlinear alternatives, suggesting that the nonlinear feature transformation provides additional modeling capacity.
Meanwhile, ReLU and SwiGLU achieve comparable performance, and we adopt ReLU as the default activation due to its simpler and more lightweight implementation.

For branch placement, the proposed pre-block design consistently achieves the best performance compared with post-block and pre- and post-block alternatives, indicating that applying the low-rank transformation before Transformer computation is more effective.

\begin{figure*}[tb]
    \centering
    \begin{minipage}{0.49\textwidth}
        \centering
        \includegraphics[width=\linewidth]{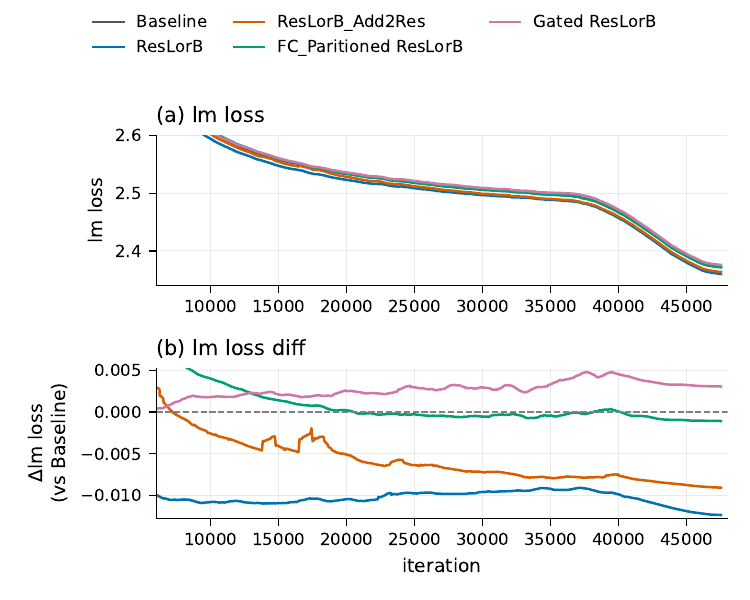}

        \small (a) Pre-Norm
    \end{minipage}
    \hfill
    \begin{minipage}{0.49\textwidth}
        \centering
        \includegraphics[width=\linewidth]{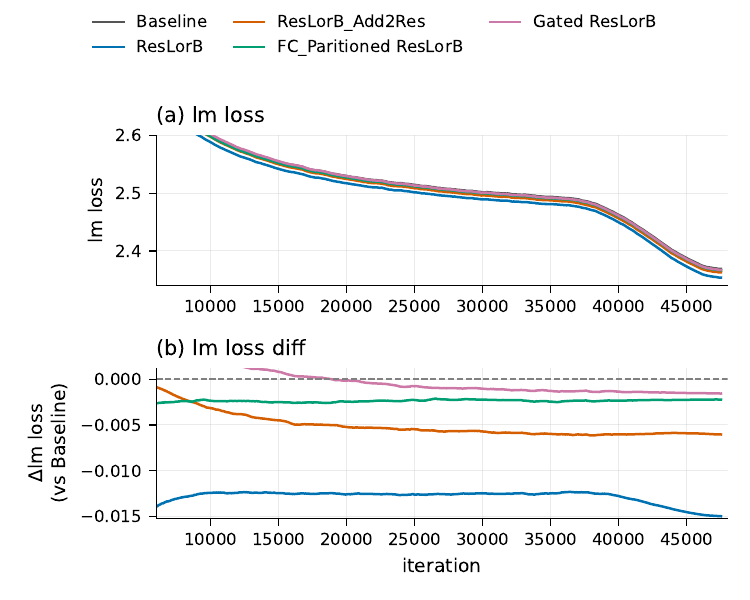}

        \small (b) Sandwich-Norm
    \end{minipage}

    \caption{
    Comparison of alternative architectural designs under different normalization schemes.
    ResLorB consistently achieves the best performance across all comparisons.
    }
    \label{fig:architecture_alternatives}
\end{figure*}

\paragraph{Alternative Comparisons}
We further compare ResLorB with several alternative
architectural designs. We first consider three alternative
branch designs: (1) a direct residual injection variant that explicitly adds the low-rank transformation to the residual stream,
\begin{equation}
\mathbf{x}_{l+1}
=
\mathbf{x}_l
+
\mathbf{W}^{2}_{l}\sigma(\mathbf{W}^{1}_{l}\mathbf{x}_l)
+
\mathcal{F}_{l}
\left(
\mathbf{x}_l+
\mathbf{W}^{2}_{l}\sigma(\mathbf{W}^{1}_{l}\mathbf{x}_l)
\right),
\end{equation}
(2) a gated input modulation variant, where $\sigma_s$ denotes the sigmoid function and $\mathbf{W}_g$ is a gate weight matrix:
\begin{equation}
\tilde{\mathbf{x}}_l
=
\sigma_s(\mathbf{x}_l\mathbf{W}_g)
\odot
\mathbf{x}_l,
\end{equation}
and (3) an FC-partitioned variant that constrains the interaction groups to follow the FC partition and apply an $n \to r \to n$ nonlinear low-rank branch within each group, i.e., four neurons per group ($n=4$, 320 groups on the 3B model). 

As shown in
Fig.~\ref{fig:architecture_alternatives}, ResLorB consistently achieves the best performance across
both normalization schemes. Direct residual injection performs similarly to ResLorB under
Pre-Norm, but exhibits a larger performance gap under Sandwich-Norm. One possible explanation is that, under Sandwich-Norm, explicitly adding the low-rank branch to the residual stream changes the effective depth and scaling behavior of the model, and may therefore require retuning the training
configuration, such as the learning rate.
In contrast, ResLorB preserves the actual depth of the network, allowing the model to be trained under the original configuration.

The gated input modulation and FC-partitioned variants introduce the same number of additional parameters as ResLorB, yet recover only a small
fraction of its gains. The former applies feature-wise scaling, while the latter restricts neuron-level interactions to predefined FC groups.
These results indicate that ResLorB's gains primarily come from its ability to learn adaptive
neuron-level interactions, rather than from additional parameter capacity alone.

\begin{figure}[tb]
\centering
\begin{minipage}{0.48\columnwidth}
\centering
\includegraphics[width=\columnwidth]{figures/GR\_ResLorB\_lm\_loss.pdf}
\caption*{(a) Training LM loss}
\end{minipage}
\hfill
\begin{minipage}{0.48\columnwidth}
\centering
\includegraphics[width=\columnwidth]{figures/GR\_ResLorB\_mtp1\_loss.pdf}
\caption*{(b) Training MTP-1 loss}
\end{minipage}

\caption{
Comparison between ResLorB and Gated Residual (GR) under the DeepSeek-V3-style 3B setting.
ResLorB consistently achieves lower training LM loss and MTP-1 loss, while combining GR with ResLorB provides additional improvements.
}
\label{fig:gr_reslorb}
\end{figure}

We also compare ResLorB under Sandwich-Norm with the contemporary Gated Residual (GR) introduced in Qwen3.8-Flash-Next \citep{qiu2026design}, which similarly introduces a low-rank gating mechanism at the read and write operations of mHC. Details of GR are provided in Appendix~\ref{app subsec implementation}. 
Following the configuration of \citet{qiu2026design}, we set the rank of GR to $d/8$, while using rank $512$ for ResLorB.
Therefore, GR introduces slightly more additional parameters than ResLorB in this setting. We set $\mathbf{H}^{res}$ to the identity matrix for the baseline as well as for GR/ResLorB, as suggested for GR.
We additionally evaluate a combined variant that incorporates both GR and ResLorB.

As shown in Fig.~\ref{fig:gr_reslorb}, ResLorB consistently achieves lower training LM loss and MTP-1 loss compared with GR. Combining GR with ResLorB
provides a further modest improvement over ResLorB alone. 
Overall, these comparisons demonstrate the effectiveness of ResLorB across different
architectural designs.


\section{Conclusions}
In this paper, we proposed ResLorB, a lightweight architectural modification that introduces a nonlinear low-rank
  branch at the input of each Transformer block to enable adaptive neuron-level interactions. Extensive experiments on
  models up to 3B/9B parameters trained on 200B/450B tokens show that ResLorB consistently improves validation loss and
  downstream performance over strong baselines, with only about 1--2\% additional parameters and small inference
  overhead. Moreover, it is fully compatible with existing multi-state architectures such as mHC, yielding further
  complementary gains. A theoretical analysis in an in-context learning setting characterizes when the low-rank branch helps. In future work, we plan to validate ResLorB on larger and more extreme sparse MoE models and to develop a fuller mechanistic account.

\clearpage
\bibliography{iclr2027_conference}
\bibliographystyle{iclr2027_conference}

\newpage
\appendix
\begin{center}
  {\LARGE\textsc{Appendix}}
\end{center}



\section{Proof of Theorem \ref{thm main}} \label{app section theory}
We first recall the nonlinear in-context learning setting considered in the theorem.
Then, we introduce several auxiliary results that will be used in the proof.

We consider i.i.d. inputs
$\mathbf{x}^{(1)},\ldots,\mathbf{x}^{(n+1)}
\sim \text{Unif}\left(\mathbb{S}^{d-1}\right)$,
and define
$g(\mathbf{x})
=\mathbf x +\left(\mathbf{1}^{\top}\mathbf{x}\right)^2\mathbf 1$.
The task vector is sampled from
$
\mathbf w\sim\mathcal N(0,I_d),$
and the labels are generated by
$
y^{(i)}
=
\mathbf w^{\top}
g(\mathbf{x}^{(i)}).$
The input sequence is
\[
\mathbf Z
=
\begin{pmatrix}
\mathbf{x}^{(1)}&\cdots&
\mathbf{x}^{(n)}&
\mathbf{x}^{(n+1)}
\\
y^{(1)}&\cdots&
y^{(n)}&
0
\end{pmatrix}.
\]
For any model \(f\), define the in-context risk as
\[
R_{\mathbf Z}(f)
=
\mathbb E_{\mathbf{Z},\mathbf{w}}
\left[
\left(
f(\mathbf Z)_{[d+1,n+1]}
+
\mathbf w^{\top}
g\left(\mathbf{x}^{(n+1)}\right)
\right)^2
\right].
\]

We consider a linear attention block with residual connection as the baseline model $f_0$, i.e., 
\begin{equation} \label{eq baseline model}
    f_{0}(\mathbf{Z}) = \mathbf{Z} + \frac{1}{n}\,\mathrm{Attn}_{\mathbf{P},\mathbf{Q}}(\mathbf{Z}),\qquad
\mathrm{Attn}_{\mathbf{P},\mathbf{Q}}(\mathbf{Z}) = \mathbf{P}\,\mathbf{Z} \mathbf{M}\,(\mathbf{Z}^\top \mathbf{Q} \mathbf{Z}),
\end{equation}
where $\mathbf{P}$ is the value weight matrix, $\mathbf{Q}$ is the reparameterization of $\mathbf{W}_k^{\top}\mathbf{W}_Q$, and $\mathbf{M} = \operatorname{diag}(I_n, 0)$ is the causal mask. 
Our ResLorB model $f_1$ can be expressed as
\begin{equation}
\label{eq low-rank model}
f_{1}(\mathbf Z)
=
\mathbf Z
+
\frac1n
\mathrm{Attn}_{\mathbf P,\mathbf Q}
(
\mathbf Z+\mathbf W_2\sigma(\mathbf W_1\mathbf Z+\mathbf b_1\mathbf 1_{n+1}^{\top})
),
\end{equation}
where \(\sigma(\cdot)\) is the ReLU activation function, and
\(\mathbf b_1\in\mathbb R^{r}\) is a hidden-layer bias. No output bias is
required by the two-layer ReLU construction in Lemma~\ref{lemma approximate x2}.

In the proof, we also consider an `ideal' ResLorB model $f_2$ defined as follows:
\begin{equation} \label{eq ideal reslorb}
    f_2(\mathbf{Z}) = \mathbf{Z} + \frac{1}{n} \text{Attn}_{\mathbf{P}, \mathbf{Q}}(\mathbf{Z}'), \quad \mathbf{Z}' = 
        \begin{pmatrix}
g\left(\mathbf{x}^{(1)}\right)&\cdots&
g\left(\mathbf{x}^{(n)}\right)&
g\left(\mathbf{x}^{(n+1)}\right)
\\
y^{(1)}&\cdots&
y^{(n)}&
0
    \end{pmatrix}.
\end{equation}
The ideal model $f_2$ assumes that the low-rank branch can exactly implement
the nonlinear feature lifting
$g(\mathbf{x}) = \mathbf x +\left(\mathbf{1}^{\top}\mathbf{x}\right)^2\mathbf 1$ before the attention operation.

We next introduce the theoretical results from
\citet{sun2025role} that will be used in our proof.

\begin{lemma}[Proposition 11, \citet{sun2025role}]
\label{lemma sun prop11}
Let $\mathbf{X} = \left(\mathbf{x}^{(1)},\ldots,\mathbf{x}^{(n+1)}\right)$ and $f_0$ be defined as above. 
For any fixed task vector $\mathbf w$,
it holds that 
\[
\mathbb E_{\mathbf{X}}
\left[
\left(
f_0(\mathbf Z)_{[d+1,n+1]}
+
\mathbf w^{\top}
g\left(\mathbf{x}^{(n+1)}\right)
\right)^2
\right] \geq
\min_{\boldsymbol\beta}
\mathbb E_{\mathbf X}
\left[
\left(
\boldsymbol\beta^\top \mathbf{x}^{(n+1)}
+
\mathbf w^\top g\left( \mathbf{x}^{(n+1)}\right)
\right)^2
\right].
\]
\end{lemma}

\begin{lemma}[Corollary of Lemma 12,  \citet{sun2025role}]
\label{lemma sun lemma12}
Let $\mathbf{Z}'$ be defined as in Eq.~(\ref{eq ideal reslorb}). For any fixed task vector $\mathbf w$ and $\mathbf{x} \sim \text{Unif}\left(\mathbb{S}^{d-1}\right),$ denote $\mathbf u = g(\mathbf{x})$ and $v = \mathbf{w}^{\top} \mathbf u$. Further define 
\[\Lambda
=
\mathbb E_{\mathbf x}
\left[
\mathbf u \mathbf{u}^{\top}
\right], \quad  \Phi
=
\operatorname{Cov}_{\mathbf x}
(
\mathbf{u}v
), \quad 
\xi
=
\mathbb E_{\mathbf x}
[
\mathbf u v
].\]
Then for a baseline model with $\mathbf \Gamma=- \Lambda^{-1}$ and
\[
\mathbf P
=
\begin{pmatrix}
0_{d\times d} & 0\\
0 & 1
\end{pmatrix},
\qquad
\mathbf Q
=
\begin{pmatrix}
\mathbf \Gamma & 0\\
0 & 0
\end{pmatrix},
\]
the prediction error satisfies
\begin{align*}
    \mathbb E_{\mathbf{X}}
\left[
\left(
f_0(\mathbf Z')_{[d+1,n+1]}
+
\mathbf w^{\top}
g\left(\mathbf{x}^{(n+1)}\right)
\right)^2
\right] = \frac{1}{n}\operatorname{tr}\left(\Lambda^{-1}\Phi \right).
\end{align*}
\end{lemma}

The following lemma gives an upper bound for a two-layer ReLU NN to approximate quadratic function.

\begin{lemma}[Lemma 7 in \cite{wu2024separation}]
\label{lemma approximate x2}
For any $q\in\mathbb N^+$, there exists a two-layer ReLU FNN $\varphi:\mathbb{R} \to \mathbb{R}$
with width $2q$ such that
\[
\left|\varphi(x)-x^2\right|\leq 4q^{-2},
\]
for all $x\in[-1,1]$.
\end{lemma}

We now begin our proof.
\begin{proof}
We will first use Lemma \ref{lemma sun prop11} for the baseline model and Lemma \ref{lemma sun lemma12} for the `ideal' ResLorB model to give an approximation bound. Then we will use Lemma \ref{lemma approximate x2} to analyze the error between the ideal ResLorB and true ResLorB model.
    
\textbf{Baseline model.}
Denote
\[
L_i = \mathbb E_{\mathbf{X}}
\left[
\left(
f_i(\mathbf Z)_{[d+1,n+1]}
+
\mathbf w^{\top}
g\left(\mathbf{x}^{(n+1)}\right)
\right)^2
\right],
\quad i=0,1,2 .
\]
By Lemma~\ref{lemma sun prop11}, for any fixed task vector $\mathbf w$,
\begin{align*}
L_0
&\geq
\min_{\boldsymbol{\beta}}
\mathbb E_{\mathbf x}
\left[
\left(
\boldsymbol{\beta}^{\top}\mathbf{x}
+
\mathbf w^{\top}g(\mathbf{x})
\right)^2
\right].
\end{align*}

Substituting
$g(\mathbf{x})=\mathbf{x}+(\mathbf{1}^{\top}\mathbf{x})^2\mathbf{1}$,
we have
\[
\boldsymbol{\beta}^{\top}\mathbf{x}
+
\mathbf w^\top g(\mathbf{x})
=
(\boldsymbol{\beta}+\mathbf w)^\top\mathbf{x}
+
(\mathbf w^\top\mathbf1)
(\mathbf1^\top\mathbf{x})^2 .
\]

Since $\mathbf{x}$ is sampled from the uniform distribution over
$\mathbb S^{d-1}$, the linear term is orthogonal to the quadratic term.
Therefore, the optimal choice is
$\boldsymbol{\beta}^{*}=-\mathbf w$, and
\[
L_0
\geq
(\mathbf w^\top\mathbf1)^2
\mathbb E_{\mathbf x}
\left[
(\mathbf1^\top\mathbf{x})^4
\right].
\]

Let
$z=\mathbf1^\top\mathbf{x}$.
Using the fourth-order moment of the uniform distribution on
$\mathbb S^{d-1}$,
\[
\mathbb E[z^4]
=
\frac{3\|\mathbf1\|_2^4}{d(d+2)}
=
\frac{3d^2}{d(d+2)}
=
\frac{3d}{d+2}.
\]
Thus,
\[
L_0
\geq
\frac{3d}{d+2}
(\mathbf w^\top\mathbf1)^2 .
\]

Since this lower bound holds for any choice of the baseline parameters, taking
first the infimum over the parameters of $f_0$ and then the expectation over
$\mathbf w\sim\mathcal N(0,I_d)$ yields
\[
\inf R_{\mathbf Z}(f_0)
\geq
\frac{3d}{d+2}
\mathbb E_{\mathbf w}
[(\mathbf w^\top\mathbf1)^2]
=
\frac{3d^2}{d+2}.
\]

\textbf{Ideal ResLorB.}
Next we consider the `ideal' ResLorB model $f_2$.
With the notations in Lemma~\ref{lemma sun lemma12}, we have
\[
L_2(\mathbf w)
=
\frac1n
\operatorname{tr}
\left(
\Lambda^{-1}\Phi
\right),
\]
where
\[
\Lambda = \mathbb E_{\mathbf x}
\left[
\mathbf u \mathbf{u}^{\top}
\right], \quad  \Phi
=
\operatorname{Cov}_{\mathbf x}
(
\mathbf{u}v
), \quad 
\mathbf u=g(\mathbf{x}),
\quad
v=\mathbf w^\top\mathbf u .
\]

We first characterize the covariance matrix $\Phi$ and the second moment
matrix $\Lambda$.
Let
\[
z=\mathbf1^\top\mathbf{x}.
\]
Since $\mathbf{x}\sim\mathrm{Unif}(\mathbb S^{d-1})$,
the random variable $z$ satisfies
\[
\mathbb E[z^2]=1,
\qquad
\mathbb E[z^4]=\frac{3d}{d+2}.
\]

For the second moment matrix, we have
\[
\Lambda
=
\mathbb E\left[g(\mathbf{x})g(\mathbf{x})^\top\right].
\]
Expanding $g(\mathbf{x})$, we obtain
\[
\Lambda
=
\mathbb E[\mathbf{x}\mathbf{x}^{\top}]
+
\mathbb E[z^2\mathbf{x}]\mathbf1^\top
+
\mathbf1\mathbb E[z^2\mathbf{x}]^\top
+
\mathbb E[z^4]\mathbf1\mathbf1^\top .
\]
By the symmetry of the spherical distribution,
\[
\mathbb E[z^2\mathbf{x}]=0,
\]
and therefore
\[
\Lambda
=
\frac1d I_d
+
\frac{3d}{d+2}\mathbf1\mathbf1^\top .
\]

Define
\[
P_\parallel=\frac1d\mathbf1\mathbf1^\top,
\qquad
P_\perp=I-P_\parallel .
\]
Then
\[
\Lambda
=
\frac1dP_\perp
+
\left(
\frac1d+\frac{3d^2}{d+2}
\right)P_\parallel .
\]
Hence,
\[
\Lambda^{-1}
=
dP_\perp
+
\frac{d(d+2)}{3d^3+d+2}P_\parallel = dP_\perp+O(d^{-1})P_\parallel .
\]

Next we bound $\operatorname{tr}(\Lambda^{-1}\Phi)$.
By direct calculation,
\[
\mathbf{u}v
=
\left(\mathbf{x}+z^2\mathbf1\right)
\left(
\mathbf{w}^{\top}\mathbf{x}
+
(\mathbf1^\top\mathbf w)z^2
\right),
\]
which can be decomposed as
\[
\mathbf{u}v
=
\mathbf{s}_1+\mathbf{s}_2+\mathbf{s}_3+\mathbf{s}_4,
\]
where
\[
\mathbf{s}_1=\mathbf{x}(\mathbf w^\top\mathbf{x}),
\qquad
\mathbf{s}_2=(\mathbf1^\top\mathbf w)z^2\mathbf{x},
\]
\[
\mathbf{s}_3=z^2\mathbf1(\mathbf w^\top\mathbf{x}),
\qquad
\mathbf{s}_4=(\mathbf1^\top\mathbf w)z^4\mathbf1 .
\]

Recall that
\[
\Lambda^{-1}
=
dP_\perp+\lambda_\parallel^{-1}P_\parallel,
\]
where
\[
\lambda_\parallel^{-1}
=
\frac{d(d+2)}{3d^3+d+2}
=
O(d^{-1}).
\]
Hence,
\[
\operatorname{tr}(\Lambda^{-1}\Phi)
=
d\operatorname{tr}(P_\perp\Phi)
+
\lambda_\parallel^{-1}
\operatorname{tr}(P_\parallel\Phi).
\]
Noting that $P_\perp^{\top}P_\perp=P_\perp$ and $P_\parallel^{\top}P_\parallel =P_\parallel$, we then have
\[
\operatorname{tr}(A\Phi)
=
\mathbb E_{\mathbf{x}}
\left[
\left\|
A(\mathbf{u}v-\mathbb E_{\mathbf{x}}[\mathbf{u}v])
\right\|^2
\right], \quad A = P_\perp, P_\parallel.
\]

We first consider the orthogonal component. Since
$\mathbf{s}_3$, $\mathbb{E}[\mathbf{s}_3]$ and $\mathbf{s}_4$, $\mathbb{E}[\mathbf{s}_4]$  are parallel to $\mathbf1$,
they vanish after projection by $P_\perp$. Therefore,
\[
P_\perp
(\mathbf{u}v-\mathbb E[\mathbf{u}v])
=
P_\perp
\left(
\mathbf{s}_1+\mathbf{s}_2
-
\mathbb E[\mathbf{s}_1+\mathbf{s}_2]
\right).
\]
By the inequality
$\|a+b\|^2\leq 2\|a\|^2+2\|b\|^2$,
we have
\[
\operatorname{tr}(P_\perp\Phi)
\leq
2\mathbb E
\left[
\left\|
P_\perp
(\mathbf{s}_1-\mathbb E[\mathbf{s}_1])
\right\|^2
\right]
+
2\mathbb E
\left[
\left\|
P_\perp\mathbf{s}_2
\right\|^2
\right],
\]
where we used $\mathbb E[\mathbf{s}_2]=0$ due to spherical symmetry.

For the first term,
\[
\mathbb E
\left[
\|\mathbf{s}_1\|^2
\right]
=
\mathbb E
\left[
(\mathbf w^\top\mathbf{x})^2
\|\mathbf{x}\|^2
\right]
=
\mathbb E
\left[
(\mathbf w^\top\mathbf{x})^2
\right]
=
\frac{\|\mathbf w\|^2}{d}.
\]
For the second term,
\[
\mathbb E
\left[
\|\mathbf{s}_2\|^2
\right]
=
(\mathbf1^\top\mathbf w)^2
\mathbb E[z^4]\|\mathbf{x}\|^2
=
(\mathbf1^\top\mathbf w)^2
\frac{3d}{d+2}.
\]
Therefore,
\[
\operatorname{tr}(P_\perp\Phi)
=
O
\left(
\frac{\|\mathbf w\|^2}{d}
+
(\mathbf1^\top\mathbf w)^2
\right).
\]

For the parallel component, it suffices to bound
\[\mathbb{E}\left\|P_\parallel\mathbf{s}_1\right\|^2 + \mathbb{E}\left\|P_\parallel\mathbf{s}_2\right\|^2 + \mathbb{E}\left\|P_\parallel\mathbf{s}_3\right\|^2 + \mathbb{E}\left\|P_\parallel\mathbf{s}_4\right\|^2. \]
For $\mathbf{s}_1$ and $\mathbf{s}_2$, since $P_\parallel$ is an orthogonal projection, we have
\[
\mathbb E\|P_\parallel\mathbf{s}_1\|^2
\leq
\mathbb E\|\mathbf{s}_1\|^2
=
\frac{\|\mathbf w\|^2}{d},
\]
and
\[
\mathbb E\|P_\parallel\mathbf{s}_2\|^2
\leq
\mathbb E\|\mathbf{s}_2\|^2
=
(\mathbf1^\top\mathbf w)^2
\mathbb E[z^4].
\]
Therefore, the contribution from the first two terms is
\[
O
\left(
\frac{\|\mathbf w\|^2}{d}
+
(\mathbf1^\top\mathbf w)^2
\right).
\]

For $\mathbf{s}_3$ and $\mathbf{s}_4$, both vectors lie in
$\operatorname{span}(\mathbf1)$, and hence
$P_\parallel\mathbf{s}_i=\mathbf{s}_i$ for $i=3,4$.
For $\mathbf{s}_3$, we have
\[
\|\mathbf{s}_3\|^2
=
\|z^2\mathbf1(\mathbf w^\top\mathbf{x})\|^2
=
d z^4(\mathbf w^\top\mathbf{x})^2.
\]
Using the bounded fourth moment of spherical distributions,
\[
\mathbb E
\left[
z^4(\mathbf w^\top\mathbf{x})^2
\right]
=
O
\left(
\frac{\|\mathbf w\|^2}{d}
\right),
\]
we obtain
\[
\mathbb E\|\mathbf{s}_3\|^2
=
O(\|\mathbf w\|^2).
\]

Similarly,
\[
\|\mathbf{s}_4\|^2
=
d(\mathbf1^\top\mathbf w)^2z^8,
\]
and therefore
\[
\mathbb E\|\mathbf{s}_4\|^2
=
d(\mathbf1^\top\mathbf w)^2
\mathbb E[z^8].
\]
Since
\[
\mathbb E[z^8]=O(1)
\]
for $\mathbf{x}\sim\mathrm{Unif}(\mathbb S^{d-1})$,
we have
\[
\mathbb E\|\mathbf{s}_4\|^2
=
O
\left(
d(\mathbf1^\top\mathbf w)^2
\right).
\]

Combining the four terms gives
\[
\operatorname{tr}(P_\parallel\Phi)
=
O
\left(
\|\mathbf w\|^2
+
d(\mathbf1^\top\mathbf w)^2
\right).
\]
Therefore, we obtain
\[
\begin{aligned}
\operatorname{tr}(\Lambda^{-1}\Phi)
&=
d\operatorname{tr}(P_\perp\Phi)
+
\lambda_\parallel^{-1}
\operatorname{tr}(P_\parallel\Phi)
\\
&=
O
\left(
\|\mathbf w\|^2
+
d(\mathbf1^\top\mathbf w)^2
\right)
+
O(d^{-1})
O
\left(
\|\mathbf w\|^2
+
d(\mathbf1^\top\mathbf w)^2
\right).
\end{aligned}
\]
Taking expectation over
$\mathbf w\sim\mathcal N(0,I_d)$, using
\[
\mathbb E\|\mathbf w\|^2=d,
\qquad
\mathbb E(\mathbf1^\top\mathbf w)^2=d,
\]
gives
\[
\mathbb E_{\mathbf w}
\operatorname{tr}(\Lambda^{-1}\Phi)
=
O(d^2).
\]
Therefore,
\[
R_{\mathbf Z}(f_2)
=
\mathbb E_{\mathbf w}[L_2(\mathbf w)]
=
O\left(\frac{d^2}{n}\right).
\]

\textbf{ResLorB.}
Finally we consider the approximation error between the ideal ResLorB model $f_2$ and the true ResLorB model $f_1$. 

Since $\mathbf{x}\sim\mathrm{Unif}(\mathbb S^{d-1})$, we have
\[
|\mathbf1^\top\mathbf{x}|
\leq
\|\mathbf1\|_2\|\mathbf{x}\|_2
=
\sqrt d .
\]
Therefore,
\[
t(\mathbf{x})=\frac{\mathbf1^\top\mathbf{x}}{\sqrt d}\in[-1,1].
\]
Set $q=\lfloor r/2\rfloor$. By Lemma~\ref{lemma approximate x2}, there exists a
two-layer ReLU network $\varphi$ of width $2q$ satisfying
\[
|\varphi(t)-t^2|\leq4q^{-2},
\]
for all $t\in[-1,1]$. Since $q\geq r/3$ for $r\geq 2$ (which holds for all
sufficiently large $d$), we have $2q\leq r$ and
\begin{equation} \label{eq phi bound}
|\varphi(t)-t^2|\leq4q^{-2}\leq\frac{36}{r^{2}},
\qquad t\in[-1,1].
\end{equation}
Because $2q\leq r$, the network $\varphi$ can be embedded into the rank-$r$ branch
by padding the remaining $r-2q$ hidden units with zeros.
We construct the approximate nonlinear lifting as
\[
\hat g(\mathbf{x})
=
\mathbf{x}
+
d\varphi
\left(
\frac{\mathbf1^\top\mathbf{x}}{\sqrt d}
\right)
\mathbf1 .
\]
Writing the $j$-th hidden unit of $\varphi$ as $c_j(\alpha_j t+\beta_j)_+$, the
corresponding parameters of the branch are
\[
(\mathbf W_1)_{j,:}
=
\Big(\tfrac{\alpha_j}{\sqrt d}\,\mathbf1_d^\top,\ 0\Big),
\qquad
(\mathbf b_1)_j=\beta_j,
\qquad
(\mathbf W_2)_{:,j}
=
\begin{pmatrix}
dc_j\mathbf1_d\\
0
\end{pmatrix},
\]
where $\mathbf W_1\in\mathbb R^{r\times(d+1)}$ and
$\mathbf W_2\in\mathbb R^{(d+1)\times r}$. The trailing zeros correspond to the
label row of $\mathbf Z$, which is therefore left unchanged by the branch.
Then the approximation error satisfies
\[
\Delta(\mathbf{x})
=
\hat g(\mathbf{x})-g(\mathbf{x})
=
d
\left(
\varphi(t(\mathbf{x}))-t(\mathbf{x})^2
\right)\mathbf1 .
\]
Hence, by Eq.~(\ref{eq phi bound}),
\[
\|\Delta(\mathbf{x})\|
\leq
d\cdot\frac{36}{r^{2}}\cdot\|\mathbf1\|
=
\frac{36d^{3/2}}{r^{2}}.
\]

Denote
\[
\delta_f
=
f_1(\mathbf Z)_{[d+1,n+1]}
-
f_2(\mathbf Z)_{[d+1,n+1]} .
\]
Then,
\begin{equation} \label{eq L1L2}
\begin{aligned}
L_1-L_2
&=
\mathbb E
\left[
\left(
f_1(\mathbf Z)_{[d+1,n+1]}
+
\mathbf w^\top g(\mathbf{x}^{(n+1)})
\right)^2
\right]-
\mathbb E
\left[
\left(
f_2(\mathbf Z)_{[d+1,n+1]}
+
\mathbf w^\top g(\mathbf{x}^{(n+1)})
\right)^2
\right]
\\
&=
\mathbb E[\delta_f^2]
+
2\mathbb E
\left[
\delta_f
\left(
f_2(\mathbf Z)_{[d+1,n+1]}
+
\mathbf w^\top g(\mathbf{x}^{(n+1)})
\right)
\right].
\end{aligned}
\end{equation}

Using the explicit form of the linear attention operator,
\[
f_2(\mathbf Z)_{[d+1,n+1]}
=
\frac1n
\sum_{i=1}^{n}
y^{(i)}
(u^{(i)})^\top
\Gamma
u^{(n+1)},
\]
and
\[
f_1(\mathbf Z)_{[d+1,n+1]}
=
\frac1n
\sum_{i=1}^{n}
y^{(i)}
(\hat u^{(i)})^\top
\Gamma
\hat u^{(n+1)},
\]
where
\[
u^{(i)}=g(\mathbf{x}^{(i)}),
\qquad
\hat u^{(i)}=\hat g(\mathbf{x}^{(i)}).
\]
Let
\[
\Delta^{(i)}
=
\hat u^{(i)}-u^{(i)} .
\]
Then,
\[
\begin{aligned}
\delta_f
=
\frac1n
\sum_{i=1}^{n}
y^{(i)}
\Big(
(\Delta^{(i)})^\top
\Gamma
u^{(n+1)}
+
(u^{(i)})^\top
\Gamma
\Delta^{(n+1)}
+
(\Delta^{(i)})^\top
\Gamma
\Delta^{(n+1)}
\Big).
\end{aligned}
\]

We first bound $\mathbb E[\delta_f^2]$. 
Using $(a+b+c)^2\leq 3(a^2+b^2+c^2)$,
it suffices to bound the three terms in the above expansion.
For the first term, since $\Delta^{(i)}$ is parallel to $\mathbf 1$,
we have
\[
\Gamma\Delta^{(i)}
=
-\lambda_{\parallel}^{-1}\Delta^{(i)},
\]
where $\lambda_{\parallel}=\Theta(d)$ is the eigenvalue of
$\Lambda$ along the $\mathbf 1$ direction. Therefore,
\[
\begin{aligned}
a:=\left|
\frac1n
\sum_{i=1}^{n}
y^{(i)}
(\Delta^{(i)})^\top
\Gamma
u^{(n+1)}
\right|
&\leq
O(d^{-1})
\frac1n
\sum_{i=1}^{n}
|y^{(i)}|
\|\Delta^{(i)}\|
\|u^{(n+1)}\|
\\
&\leq
O(d^{1/2}r^{-2})
\|u^{(n+1)}\|
\frac1n
\sum_{i=1}^{n}
|y^{(i)}|,
\end{aligned}
\]
where we used $\left\|\Delta^{(i)}\right\|
\leq
36d^{3/2}r^{-2}$.
Consequently,
\[
\begin{aligned}
\mathbb E[a^2]\leq
O(dr^{-4})
\mathbb E[\|u\|^2]
\mathbb E[y^2]=
O(d^3r^{-4}\|\mathbf w\|^2),
\end{aligned}
\]
where $\mathbb E[\|u\|^2]=O(d)$
and
\[
\mathbb E[y^2]
=
\mathbf w^\top\Lambda\mathbf w
=
O(d\|\mathbf w\|^2).
\]

For the second term, similarly,
\[
\begin{aligned}
b:=\left|
\frac1n
\sum_{i=1}^{n}
y^{(i)}
(u^{(i)})^\top
\Gamma
\Delta^{(n+1)}
\right|\leq
O(d^{1/2}r^{-2})
\frac1n
\sum_{i=1}^{n}
|y^{(i)}|
\|u^{(i)}\|.
\end{aligned}
\]
Thus,
\[
\begin{aligned}
\mathbb E[b^2] &\leq
O(dr^{-4})
\mathbb E[y^2\|u\|^2]\leq
O(dr^{-4})
\sqrt{
\mathbb E[y^4]
\mathbb E[\|u\|^4]
}
=
O(d^3r^{-4}\|\mathbf w\|^2).
\end{aligned}
\]

For the third term,
\[
\begin{aligned}
c:=
\left|
\frac1n
\sum_{i=1}^{n}
y^{(i)}
(\Delta^{(i)})^\top
\Gamma
\Delta^{(n+1)}
\right|
&\leq
O(d^{-1})
\frac1n
\sum_{i=1}^{n}
|y^{(i)}|
\|\Delta^{(i)}\|
\|\Delta^{(n+1)}\|
\\
&\leq
O(d^2r^{-4})
\frac1n
\sum_{i=1}^{n}
|y^{(i)}|.
\end{aligned}
\]
Therefore,
\[
\mathbb E[c^2]
\leq
O(d^4r^{-8})
\mathbb E[y^2]
=
O(d^5r^{-8}\|\mathbf w\|^2)
\leq
O(d^3r^{-4}\|\mathbf w\|^2),
\]
where the last inequality uses $r^4\geq d^2$, which is implied by
$r\geq d^{3/4+\epsilon}$.
Combining the above bounds, we obtain
\[
\mathbb E[\delta_f^2]
=
O(d^3r^{-4}\|\mathbf w\|^2).
\]

All expectations in this part are over $\mathbf X$ with the task vector
$\mathbf w$ fixed, so the bounds below are functions of $\mathbf w$.
By the Cauchy--Schwarz inequality, Eq.~(\ref{eq L1L2}) gives
\[
\begin{aligned}
|L_1-L_2|
&\leq
\mathbb E[\delta_f^2]
+
2
\sqrt{\mathbb E[\delta_f^2]}
\sqrt{
\mathbb E
\left[
\left(
f_2(\mathbf Z)_{[d+1,n+1]}
+
\mathbf w^\top g(\mathbf{x}^{(n+1)})
\right)^2
\right]
}
\\
&=
\mathbb E[\delta_f^2]
+
2\sqrt{\mathbb E[\delta_f^2]L_2(\mathbf w)}.
\end{aligned}
\]
Since the right-hand side is evaluated at the same fixed $\mathbf w$, we use the
$\mathbf w$-dependent upper bound on the ideal risk derived above: there exist
absolute constants $C,C'>0$, independent of $d$, $n$, $r$ and $\mathbf w$, such
that
\[
L_2(\mathbf w)
\leq
\frac{C}{n}\left(\|\mathbf w\|^2+d(\mathbf1^\top\mathbf w)^2\right),
\qquad
\mathbb E[\delta_f^2]
\leq
C'd^3r^{-4}\|\mathbf w\|^2.
\]
This yields
\[
|L_1-L_2|
\leq
O(d^3r^{-4}\|\mathbf w\|^2)
+
O\left(
\frac{d^{3/2}}{r^{2}\sqrt n}
\|\mathbf w\|
\sqrt{
\|\mathbf w\|^2+d(\mathbf1^\top\mathbf w)^2
}
\right).
\]
Taking expectation over
$\mathbf w\sim\mathcal N(0,I_d)$ and using
\[
\mathbb E[\|\mathbf w\|^2]=d,
\qquad
\mathbb E[(\mathbf1^\top\mathbf w)^2]=d,
\]
the Cauchy--Schwarz inequality gives
\[
\begin{aligned}
\mathbb E_{\mathbf w}
\left[
\|\mathbf w\|
\sqrt{
\|\mathbf w\|^2+d(\mathbf1^\top\mathbf w)^2
}
\right]
&\leq
\sqrt{
\mathbb E[\|\mathbf w\|^2]\,
\mathbb E\left[\|\mathbf w\|^2+d(\mathbf1^\top\mathbf w)^2\right]
}
\\
&=
O(d^{3/2}),
\end{aligned}
\]
and therefore
\[
\mathbb E_{\mathbf w}[|L_1-L_2|]
=
O(d^4r^{-4})
+
O\left(\frac{d^3}{r^{2}\sqrt n}\right).
\]

Combining all above, and recalling that the baseline lower bound holds for any
choice of its parameters while the upper bound for $f_1$ is attained by the
construction above, we have
\[
\inf R_{\mathbf Z}(f_0) - \inf R_{\mathbf Z}(f_1) \geq \frac{3d^2}{d+2} - O\left(\frac{d^2}{n}\right) - O(d^4r^{-4})
-
O\left(\frac{d^3}{r^{2}\sqrt n}\right),
\]
where the infima are taken over the parameters of the respective models.
Under the conditions of the theorem, $n\geq d^{1+\delta}$ and
$r\geq d^{3/4+\epsilon}$ with $\delta>0$ and $0<\epsilon<\frac14$, we have
\[
\frac{d^2}{n}\leq d^{1-\delta}=o(d),
\qquad
\frac{d^4}{r^4}\leq d^{1-4\epsilon}=o(d),
\]
and
\[
\frac{d^3}{r^{2}\sqrt n}
\leq
d^{3-\frac32-2\epsilon-\frac{1+\delta}{2}}
=
d^{1-2\epsilon-\delta/2}
=
o(d).
\]
Since $3d^2/(d+2)=\Theta(d)$, all error terms are of smaller order than the
leading term, and therefore
\[
\inf R_{\mathbf Z}(f_0)-\inf R_{\mathbf Z}(f_1)
=
\Omega(d),
\]
which proves the theorem.

\end{proof}

\begin{remark}
In \citet{sun2025role}, the authors show that, when approximating certain quadratic functions, a deep network consisting only of linear attention layers cannot achieve better accuracy than a linear predictor, whereas a deep network consisting of a bilinear layer composed with attention can substantially improve the approximation capability. 
Compared with their setting, our analysis omits the post-attention MLP block while quantifying the error induced by the ReLU low-rank branch. This design choice potentially leaves the MLP block in ResLorB available for more complex functionalities, such as key-value memorization or knowledge storage \citep{geva2021transformer, dai2022knowledge}.
\end{remark}

\section{Experimental Details}
\label{sec:exp-details}
This appendix provides detailed model configurations, training hyperparameters, and implementation settings for all experiments.

\subsection{Interaction Pattern}\label{app subsec interaction}
We provide details of the correlation analysis in Section~\ref{subsec 4.1}. For each of the 24 sublayers, we collect its input activations $\mathbf{X}\in\mathbb{R}^{T\times d^*}$, where $T$ is the number of sampled tokens, and $d^* = d$ for FC and $d^* = md$ for mHC, respectively. We standardize each neuron across tokens and compute the Pearson correlation matrix:
\begin{equation}
    r_{ij}
    =
    \frac{
    \sum_{t=1}^{T}(X_{ti}-\bar{X}_i)(X_{tj}-\bar{X}_j)
    }{
    \sqrt{\sum_{t=1}^{T}(X_{ti}-\bar{X}_i)^2}
    \sqrt{\sum_{t=1}^{T}(X_{tj}-\bar{X}_j)^2}
    },
\end{equation}
where $\bar{X}_i$ denotes the mean activation of neuron $i$ across tokens. We use the absolute correlation $|r_{ij}|$ and average the correlation matrices across the 24 sublayers. 

\begin{figure}[tb]
    \centering
    \includegraphics[width=0.49\columnwidth]{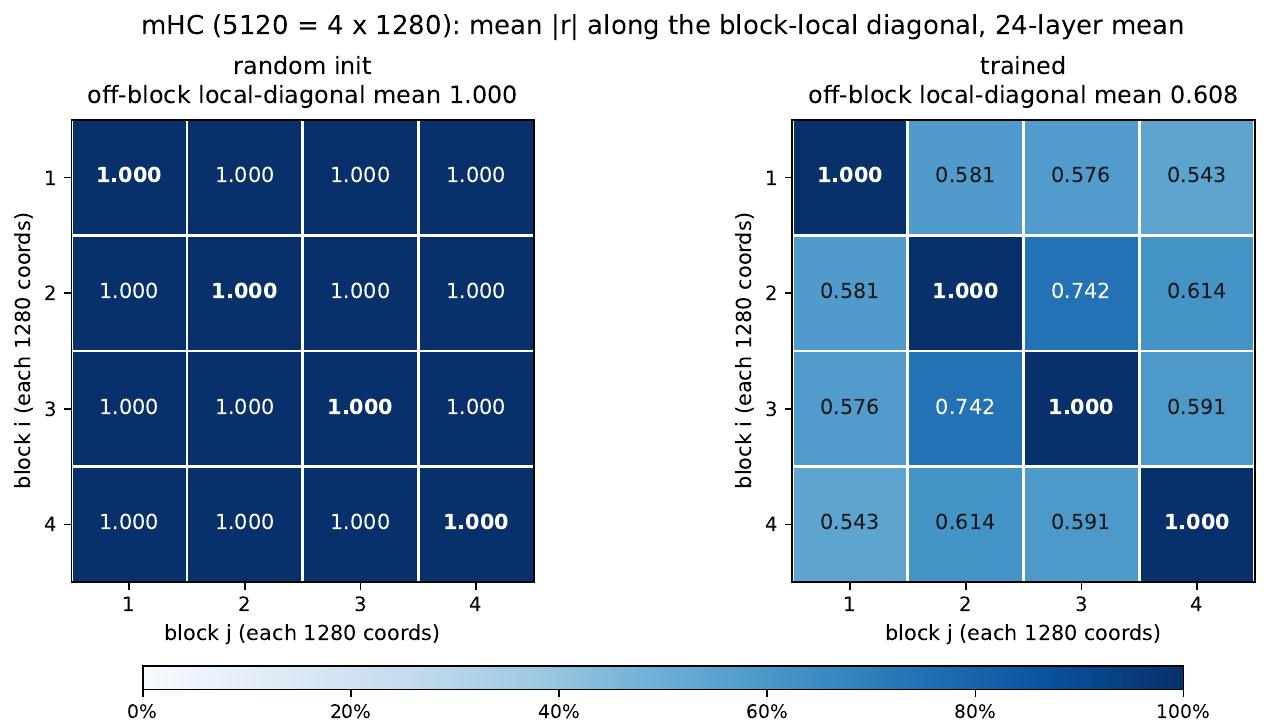}
    \hfill
    \includegraphics[width=0.49\columnwidth]{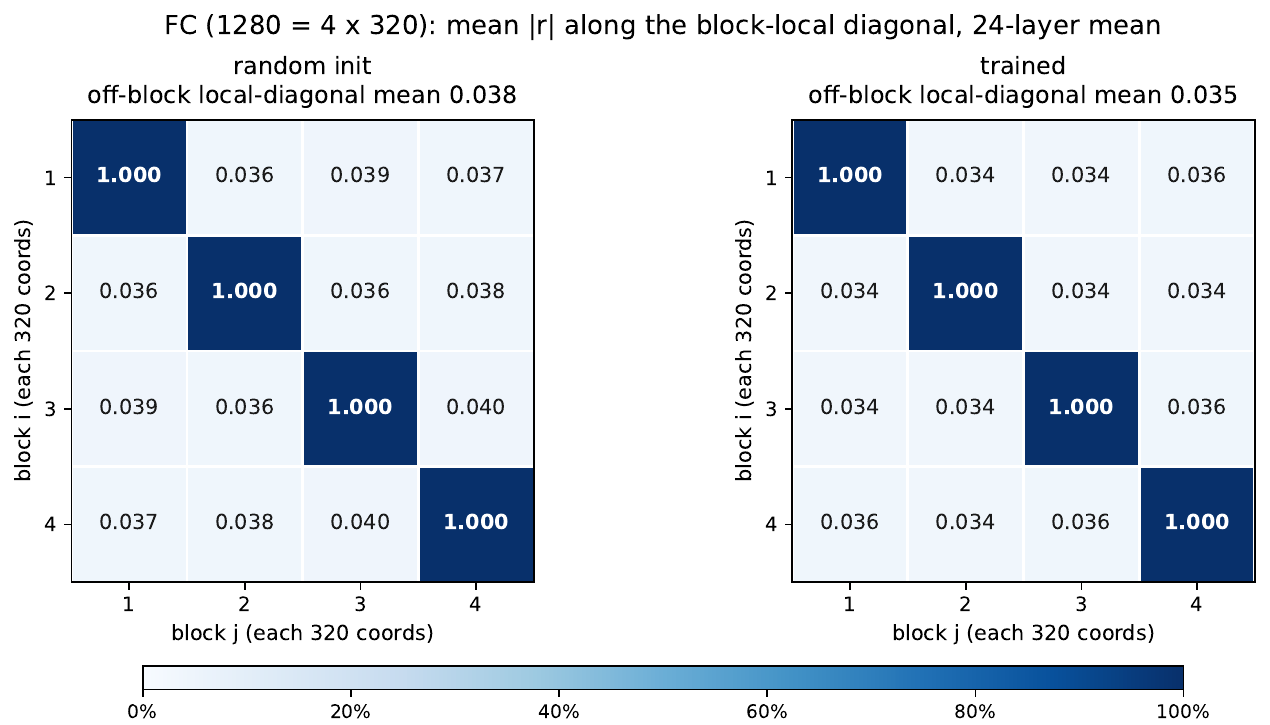}
    \caption{
    Mean value within diagonal blocks of the absolute correlation matrices under mHC (left) and FC (right), at initialization (left panel of each heatmap) and after training (right panel of each heatmap).
    }
\label{fig:block_diag_mean}
\end{figure}

Quantitatively, we visualize the mean absolute correlations within each diagonal block of the correlation matrices, where each block corresponds to one stream. As shown in Fig.~\ref{fig:block_diag_mean}, all diagonal-block values of mHC are 1 at initialization, due to its initialization scheme that replicates the same hidden states across streams. After training, these values remain high, ranging from 0.54 to 0.74. In contrast, the corresponding values in FC remain around 0.03--0.04 at both initialization and after training, more than an order of magnitude lower than those of trained mHC.

\subsection{LLaMA-Series Experiments}
\paragraph{Model Configurations}
Table~\ref{tab:llama-config} summarizes the model configurations used throughout the LLaMA experiments. Following the Chinchilla scaling law, all models are trained for approximately one data epoch.

\begin{table}[tb]
\centering
\caption{Model configurations for LLaMA experiments.}
\label{tab:llama-config}
\begin{tabular}{lcccccc}
\toprule
Model & Layers & Hidden & FFN & Heads & Vocab & Tokens \\
\midrule
60M  & 8  & 512  & 1376 & 8  & 32K & 1.4B \\
130M & 12 & 768  & 2048 & 12 & 32K & 2.6B \\
350M & 24 & 1024 & 2736 & 16 & 32K & 7.8B \\
\bottomrule
\end{tabular}
\end{table}

For the baseline configurations, we follow the implementation and hyperparameter settings of LAUREL and NOBLE described in their original papers whenever applicable.
Frac-Connection (FC) is implemented following the mHC-style parameterization, where the interaction matrices are parameterized by sigmoid gates with the scaling parameter $\alpha$ initialized to 0.01. The number of fractions is fixed to 4 throughout all experiments.

For ResLorB, the bottleneck ranks are set to 64, 48, and 64 for the 60M, 130M, and 350M models, respectively, corresponding to approximately 1--2\% additional parameters. The low-rank matrices are initialized using the same Gaussian initialization as the other trainable parameters in the model. 

\paragraph{Training Hyperparameters}
Unless otherwise specified, all LLaMA models are trained using AdamW with the default $\beta_1$ and $\beta_2$ values in PyTorch, a weight decay of 0.1, and bfloat16 mixed precision. Weight decay is not applied to normalization layers or bias parameters. The global batch size is set to 512 and the sequence length is 256.

We sweep the peak learning rate over the following search grid:
\[\left\{10^{-3}, 1.5\times10^{-3}, 2\times 10^{-3}, 2.5\times 10^{-3}, 3\times 10^{-3}  \right\}. \]
The peak learning rates are set to $3\times10^{-3}$, $1.5\times10^{-3}$, and $1\times10^{-3}$ for the 60M, 130M, and 350M models, respectively. These are the values selected for the baseline. For every other method, the peak learning rate is selected separately for each model scale from the same grid. We adopt a learning-rate schedule consisting of 10\% linear warmup followed by cosine decay to $10^{-4}$ of the peak learning rate. No gradient clipping or dropout is utilized throughout training.

Our implementation is based on the official GaLore \citep{DBLP:conf/icml/Zhao0CWAT24} codebase with minor fixes to the validation pipeline and total batch-size computation.

\subsection{DeepSeek-V3-Series Experiments}\label{app subsec dpsk 3b}

\paragraph{Model Configurations}

We adopt DeepSeek-V3-style 3B and 9B model architectures following the configurations in Table 5 of \citet{xie2025mhc}. Both models use a
Mixture-of-Experts architecture, with the hidden dimensions, attention configurations, MLA
(Multi-head Latent Attention) components, and expert configurations following the corresponding settings in the reference implementation. Unless otherwise specified, all architectural components follow the original implementation.

For completeness, the main configurations are summarized as follows. The 3B model has a hidden dimension of 1280, 64 experts with top-6 routing, and one MTP layer. For Sandwich-Norm experiments, the
output normalization scale is initialized to 0.03.
The 9B model has a hidden dimension of 1920, 64 experts with top-6 routing, and one MTP layer. Its output normalization scale is
initialized to 0.003 for Sandwich-Norm experiments.


For experiments with mHC, we follow the official implementation with four interaction streams and initialize the interaction scaling parameter $\alpha$ to 0.01.
For ResLorB, the bottleneck rank is set to 512 throughout all DeepSeek-3B experiments and 768 for the 9B experiment. The low-rank matrices are initialized using the same Gaussian initialization as the Transformer parameters.

\paragraph{Training Hyperparameters}

Both the 3B and 9B model are 
trained on a mixed dataset based on Dolma 3 \citep{olmo2025olmo}. 

For the 3B model, we use AdamW with $\beta_1=0.9$ and $\beta_2=0.95$, a weight decay of 0.1, and gradient clipping with a maximum norm of 1.0. Weight decay is disabled for normalization layers and bias parameters. We use mixed-precision
training, with bfloat16 for most compute-intensive operations and float32 for numerically sensitive
operations. The global batch size is 1024, and the sequence length is 4096. We adopt a WSD learning-rate schedule with a peak learning rate of $8.6\times10^{-4}$ and a minimum learning rate of $7\times10^{-6}$. The learning rate is linearly warmed up over the first 8.3B tokens and decays during the final 50B tokens.

For the 9B model, we adopt a Kimi-style Muon optimizer while using AdamW for embedding and 1-D parameters. We also optimize the ResLorB branch parameters with AdamW, as it provides slightly better performance than Muon for this component in our experiments. Other optimizer configurations, including $\beta$ coefficients and weight decay, as well as the mixed-precision strategy, follow those used for the 3B model.
The global batch size is 2048, and the sequence length is 4096. We also adopt a WSD learning-rate
schedule, with a peak learning rate of $5.9\times10^{-4}$ and a minimum learning rate of
$7\times10^{-6}$. The learning rate is linearly warmed up over the first 16.7B tokens, followed by a stable phase and a cosine decay over the final 50B tokens.

\subsection{Evaluation Protocol}
We evaluate pretrained checkpoints using the \texttt{lm-evaluation-harness} framework \citep{eval-harness}, with consistent protocols across models within each model scale.

For the 3B models, we evaluate seven benchmarks: ARC-Challenge, BBH, DROP, HellaSwag, MMLU, PIQA, and TriviaQA. We use zero-shot evaluation for ARC-Challenge and PIQA, 3-shot for BBH and DROP, 10-shot for HellaSwag, and 5-shot for MMLU and TriviaQA. We report normalized accuracy for ARC-Challenge, HellaSwag, and PIQA; exact match for BBH; F1 for DROP; accuracy for MMLU; and whitespace-normalized exact match for TriviaQA.

For the 9B models, we evaluate ten benchmarks: ARC-Challenge, BBH, DROP, GSM8K, HellaSwag, LAMBADA, MATH, MBPP, MMLU, and TriviaQA. We use greedy decoding without a chat template, concatenating demonstrations directly into the prompt. We apply zero-shot evaluation to ARC-Challenge and LAMBADA; 3-shot to BBH, DROP, and MBPP; 4-shot to MATH; 5-shot to MMLU and TriviaQA; 8-shot to GSM8K; and 10-shot to HellaSwag. BBH uses the harness's 3-shot chain-of-thought variant. We report normalized accuracy for ARC-Challenge and HellaSwag; accuracy for LAMBADA and MMLU; exact match for BBH; F1 for DROP; case-, punctuation-, and whitespace-insensitive exact match for TriviaQA; execution-based pass@1 for MBPP; and \texttt{math\_verify} accuracy for MATH. MMLU and MATH scores are aggregated over their respective subject subsets.



\subsection{Implementation Details}
\label{app subsec implementation}
\paragraph{Frac-Connection}

For all experiments involving Frac-Connection (FC), we adopt an implementation based on the mHC formulation~\citep{xie2025mhc}, which provides a more general parameterization of the interaction matrices.
Specifically, following Eq.~(7) of mHC, given the reshaped input $\hat{\mathbf{S}}_l\in \mathbb{R}^{n\times d/n}$, we first compute
$\hat{\mathbf{s}}'_l=\mathrm{RMSNorm}(\mathrm{flatten}(\hat{\mathbf{S}}_l))\in \mathbb{R}^{1\times d}$.
The interaction matrices are then parameterized as
\begin{align*}
\hat{\mathbf{H}}^{pre}_l &=
\sigma_s(\hat{\alpha}^{pre}_l(\hat{\mathbf{s}}'_l \varphi^{pre}_l)+\mathbf{b}^{pre}_l),\\
\hat{\mathbf{H}}^{post}_l &=
2\sigma_s(\hat{\alpha}^{post}_l(\hat{\mathbf{s}}'_l\varphi^{post}_l)+\mathbf{b}^{post}_l),\\
\hat{\mathbf{H}}^{res}_l &=
\mathrm{SK}(\hat{\alpha}^{res}_l\mathrm{mat}(\hat{\mathbf{s}}'_l\varphi^{res}_l)+\mathbf{b}^{res}_l),
\end{align*}
where $\varphi^{post}_l \in \mathbb{R}^{d\times n}, \varphi^{pre}_l, \varphi^{res}_l\in \mathbb{R}^{d\times n^2}$, $\sigma_s(\cdot)$ denotes the sigmoid function and $\mathrm{SK}(\cdot)$ denotes the Sinkhorn-Knopp normalization.

Recent observations suggest that directly using an identity matrix for the residual interaction component can be more effective than enforcing a doubly stochastic constraint~\citep{su2025hyperconnection}.
Therefore, we evaluate several FC variants, including the original FC formulation, the full mHC-style FC, and the mHC-style FC with $\hat{\mathbf{H}}^{res}_l=\mathbf{I}$.
We further investigate different initialization strategies for the interaction matrices. The corresponding results on LLaMA-60M and LLaMA-130M are summarized in Table~\ref{tab:fc_variants}. Specifically, $\varphi^{pre}$, $\varphi^{post}$, and $\varphi^{res}$ are initialized to $0$. In the ``no tuning'' setting, all learnable parameters $\mathbf{b}^{pre}, \mathbf{b}^{post}$ and $\mathbf{b}^{res}$ are initialized to $0$, while in the ``init tuning'' setting, we initialize $\hat{\mathbf{H}}^{pre}$ close to identity matrices by setting the diagonal elements of $\mathbf{b}^{pre}$ to $4$ and the off-diagonal elements to $-4$, resulting in $\sigma(4)\approx0.98$.

As shown in Table~\ref{tab:fc_variants}, the mHC-style FC with identity residual interaction and tuned initialization achieves the near-best performance among all variants.
Therefore, we use this configuration for all FC-based experiments reported in the main paper.

\begin{table}[t]
\centering
\caption{Ablation study of different Frac-Connection implementations and initialization strategies on LLaMA models.}
\label{tab:fc_variants}
\begin{tabular}{lcc}
\toprule
\textbf{Method} & \textbf{60M Loss} & \textbf{130M Loss} \\
\midrule
Original FC & 3.392 & 3.161 \\
mHC-style FC (No Tune) & 3.437  &  3.207 \\
mHC-style FC, $\mathbf{H}^{res}=\mathbf{I}$ (No Tune) & 3.368 & 3.137 \\
mHC-style FC (Tuned Init) & 3.343 & \textbf{3.116} \\
mHC-style FC, $\mathbf{H}^{res}=\mathbf{I}$ (Tuned Init) & \textbf{3.338} & 3.118 \\
\bottomrule
\end{tabular}
\end{table}

In the original FC paper \citep{zhu2025frac}, the authors use 4 streams as the recommended setting for FC.
Fig.~\ref{fig:fc scaling} in the main text shows that increasing the number of streams from 4 to 8 and 16 yields nearly identical LM loss. This observation is also consistent with the trend reported in Fig.~4 of \citet{zhu2025frac}, where increasing the number of streams from 2 to 4 provides only marginal additional gains. Therefore, we use 4 streams as the default configuration for FC throughout the paper.

\paragraph{Low-Rank Branch Variants}

In addition to the default ReLU-based pre-block ResLorB, we investigate several alternative designs of the low-rank branch, including different nonlinear transformations and branch placements in Section~\ref{subsec ablation}.

Recall that the default ResLorB used throughout the paper applies a nonlinear low-rank transformation before each Transformer block:
\begin{align*}
\tilde{\mathbf{x}}_l
&=
\mathbf{x}_l
+
\mathbf{W}^{2}_l
\sigma(\mathbf{W}^{1}_l\mathbf{x}_l), \\
    \mathbf{x}_{l+1}
&=
\mathbf{x}_l+\mathcal{F}_l(\tilde{\mathbf{x}}_l),
\end{align*}
where $\mathbf{W}^{1}_l\in\mathbb{R}^{r\times d}$, 
$\mathbf{W}^{2}_l\in\mathbb{R}^{d\times r}$, and
$\sigma(\cdot)=\mathrm{ReLU}(\cdot)$.
Beyond the default pre-block placement, we evaluate two alternative branch locations in Section~\ref{subsec ablation}.
For the post-block variant, the low-rank transformation is applied after the Transformer block output:
\begin{equation*}
\begin{aligned}
\mathbf{y}_l &= \mathcal{F}_l(\mathbf{x}_l),\\
\mathbf{x}_{l+1}
&=
\mathbf{x}_l+\mathbf{y}_l
+
\mathbf{W}^{2}_l\sigma(\mathbf{W}^{1}_l\mathbf{y}_l).
\end{aligned}
\end{equation*}
For the pre- and post-block variant, both branches are applied simultaneously:
\begin{equation*}
\begin{aligned}
\tilde{\mathbf{x}}_l
&=
\mathbf{x}_l
+
\mathbf{W}^{pre,2}_{l}
\sigma(\mathbf{W}^{pre,1}_{l}\mathbf{x}_l),\\
\mathbf{y}_l
&=
\mathcal{F}_l(\tilde{\mathbf{x}}_l),\\
\mathbf{x}_{l+1}
&=
\mathbf{x}_l+\mathbf{y}_l
+
\mathbf{W}^{post,2}_{l}
\sigma(\mathbf{W}^{post,1}_{l}\mathbf{y}_l).
\end{aligned}
\end{equation*}
For fair comparison, the total parameter budget of different placement variants is matched by adjusting the branch rank.

\paragraph{Gated Residual}
Following the notation of Eq.~(\ref{eq hyper connections}), GR first normalizes each stream independently with its own gain $\boldsymbol{\gamma}_i\in \mathbb{R}^{d}$, and predicts an \emph{elementwise} gate from all streams through a low-rank bottleneck:
\begin{align}
\hat{\mathbf{S}}_{l,i} &= \mathrm{RMSNorm}(\mathbf{S}_{l,i};\boldsymbol{\gamma}_i), \quad i=1,\ldots,m, \label{eq gr norm}\\
\mathbf{G}_l &= \mathrm{unvec}\Big(\sigma_s\big(\mathbf{W}^{u}_l\,\mathrm{SiLU}\big(\tfrac{1}{m}\mathbf{W}^{d}_l\,\mathrm{vec}(\hat{\mathbf{S}}_l)\big)\big)\Big)\in\mathbb{R}^{m\times d}, \label{eq gr gate}
\end{align}
where $\mathbf{W}^{d}_l\in\mathbb{R}^{r_g\times md}$ and $\mathbf{W}^{u}_l\in\mathbb{R}^{md\times r_g}$ form the bottleneck of rank $r_g=d/8$, and $\mathrm{vec}(\cdot)$ stacks the $m$ streams into a vector of length $md$. The block input is the average of the gated streams,
\begin{equation}
\mathbf{x}_l = \frac{1}{m}\sum_{i=1}^{m}\mathbf{G}_{l,i}\odot\hat{\mathbf{S}}_{l,i}, \label{eq gr read}
\end{equation}
which generalizes the read operator $\mathbf{H}^{pre}_l$ from a per-stream scalar to an elementwise gate. The write operator is also data-dependent, but remains a per-stream scalar,
\begin{equation}
\mathbf{s}_l = 2\sigma_s\Big(\frac{1}{m}\mathbf{W}^{w}_l\,\mathrm{vec}(\hat{\mathbf{S}}_l)\Big)\in\mathbb{R}^{1\times m}, \qquad
\mathbf{S}_{l+1} = \mathbf{S}_l + \mathbf{s}_l^{\top}\mathcal{F}_l(\mathbf{x}_l), \label{eq gr write}
\end{equation}
with $\mathbf{W}^{w}_l\in\mathbb{R}^{m\times md}$. Finally, the mixing matrix is removed altogether by setting $\mathbf{H}^{res}_l=\mathbf{I}$.  Since the read in Eq.~(\ref{eq gr read}) already performs normalization and gating, the standalone pre-normalization of the Transformer block is removed as well. GR also discards the static terms used in HC/mHC, requires no special initialization, and is instantiated separately for the attention and MLP sub-blocks of each layer.

\section{Additional Experiments}\label{app sec additional exps}

\subsection{Supplementary 3B Results}
\label{app subsec supplementary 3b}
This section provides supplementary results for the DeepSeek-V3-style 3B experiments in Fig.~\ref{fig:scaling}. 

\paragraph{Training Performance}
We report the
validation LM loss and MTP-1 loss curves of the standalone and combined ResLorB variants.

\begin{figure*}[tb]
    \centering
    \begin{minipage}{0.49\textwidth}
        \centering
        \includegraphics[width=\linewidth]{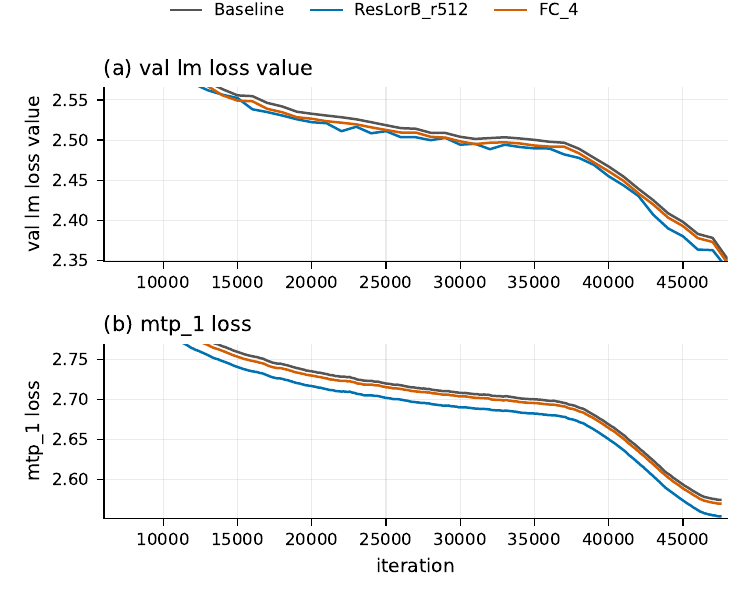}

        \small (a) Pre-Norm
    \end{minipage}
    \hfill
    \begin{minipage}{0.49\textwidth}
        \centering
        \includegraphics[width=\linewidth]{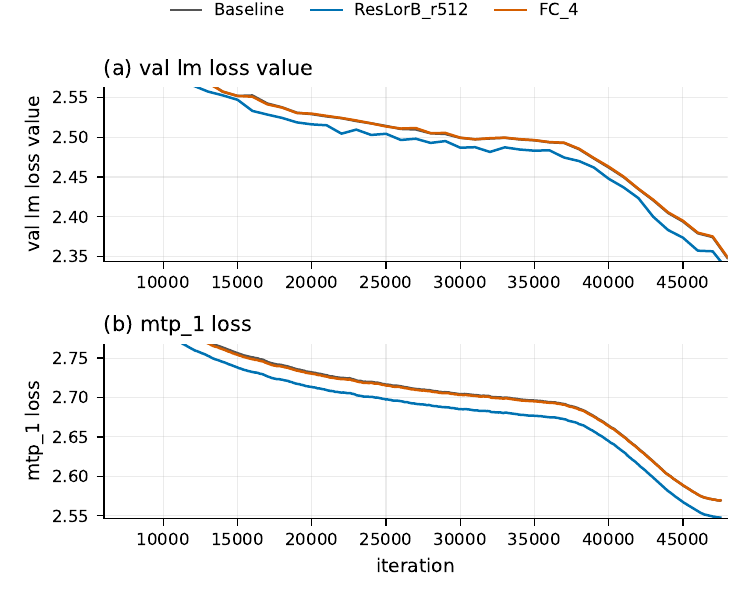}

        \small (b) Sandwich-Norm
    \end{minipage}

    \caption{
    Validation LM loss and MTP-1 loss curves of the DeepSeek-V3-style 3B models under different normalization schemes.
    The upper and lower plots show the validation LM loss and MTP-1 loss, respectively.
    }
    \label{fig:scaling_appendix}
\end{figure*}

\begin{figure}[tb]
\centering

\begin{minipage}{0.48\columnwidth}
\centering
\includegraphics[width=\columnwidth]{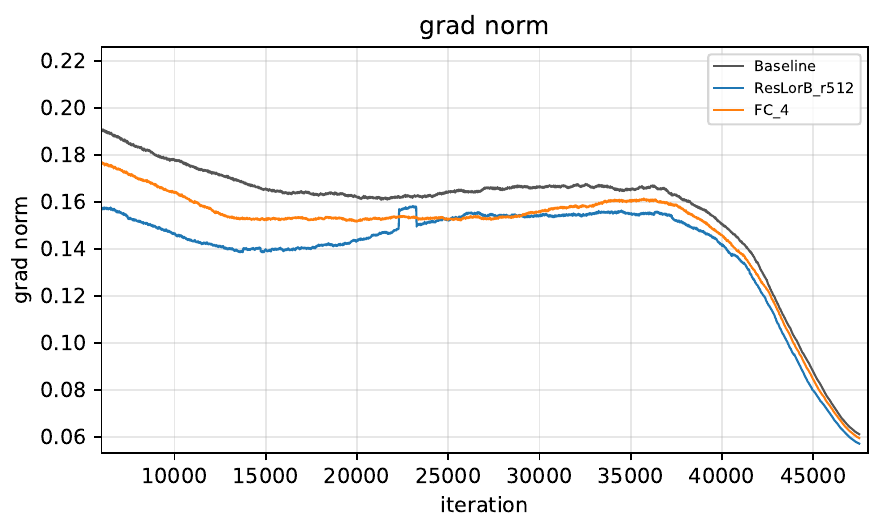}
\caption*{(a) Pre-Norm}
\end{minipage}
\hfill
\begin{minipage}{0.48\columnwidth}
\centering
\includegraphics[width=\columnwidth]{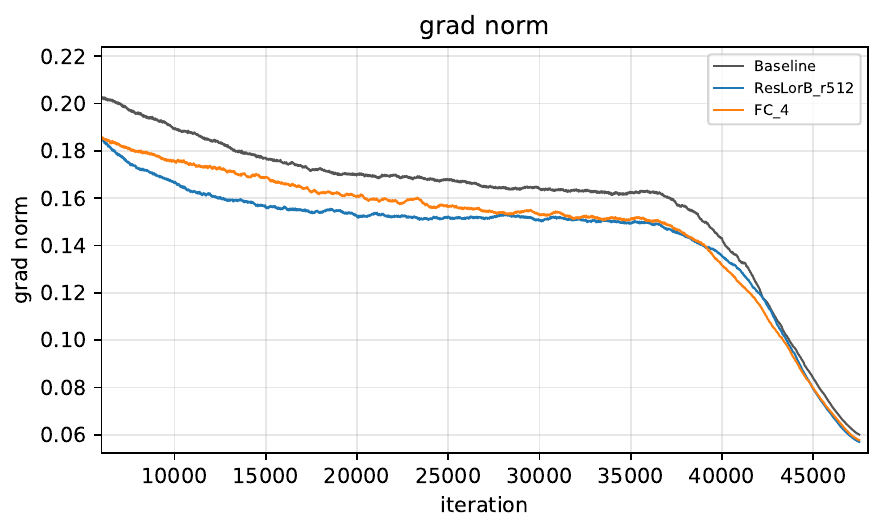}
\caption*{(b) Sandwich-Norm}
\end{minipage}

\caption{
Gradient norm during training under different normalization schemes.
ResLorB maintains comparable or smaller gradient norms compared with the baseline, indicating stable optimization behavior under both Pre-Norm and Sandwich-Norm settings.
}
\label{fig:gradnorm}
\end{figure}


As shown in Fig.~\ref{fig:scaling_appendix}, the
validation LM loss and MTP-1 loss exhibit trends
consistent with the training LM loss in Fig.~\ref{fig:scaling}. ResLorB consistently achieves
lower losses under both normalization settings, with
a more pronounced improvement in MTP-1 loss, where the gap is approximately 0.02.



\paragraph{Training Stability}

We further analyze the optimization dynamics of ResLorB by tracking the gradient norm throughout pretraining.
Fig.~\ref{fig:gradnorm} compares ResLorB with the baseline model under both Pre-Norm and Sandwich-Norm settings.

Under the Sandwich-Norm configuration, ResLorB consistently exhibits smaller gradient norms than the baseline, suggesting a more stable optimization trajectory.
Under the Pre-Norm configuration, the gradient norms also remain smaller compared with the baseline, although occasional moderate spikes appear during training.
These observations indicate that ResLorB does not introduce significant optimization instability, while Sandwich-Norm provides a particularly favorable regime for training ResLorB.

\paragraph{Load Balancing}
Since ResLorB modifies the block input representation, we further investigate whether the additional low-rank transformation affects the routing behavior of MoE layers.
We analyze two commonly used load balancing metrics on the DeepSeek-V3-style 3B model: sequence-level load balancing loss and maximum routing violation.

Following DeepSeek-V3 \citep{liu2024deepseek}, the sequence-level load balancing loss is defined as
\begin{equation}
L_{\mathrm{seq}}
=
\alpha N_r
\sum_{i=1}^{N_r} f_i P_i,
\end{equation}
where $N_r$ denotes the total number of routed experts, $f_i$ denotes the normalized routing frequency of expert $i$ within a sequence and $P_i$ represents the average normalized routing score.
We further measure the maximum routing violation (MaxVio) \citep{wang2024auxiliary}, which quantifies the largest deviation of expert load from the ideal balanced allocation:
\begin{equation}
\mathrm{MaxVio}
=
\max_i
\left|
\frac{N_r c_i}{K_rT}-1
\right|,
\end{equation}
where $K_r$ is the number of experts each token is routed to, $T$ is the total number of tokens,
and $c_i$ denotes the number of tokens routed to expert $i$.

\begin{figure*}[tb]
    \centering
    \begin{minipage}{0.49\textwidth}
        \centering
        \includegraphics[width=\linewidth]{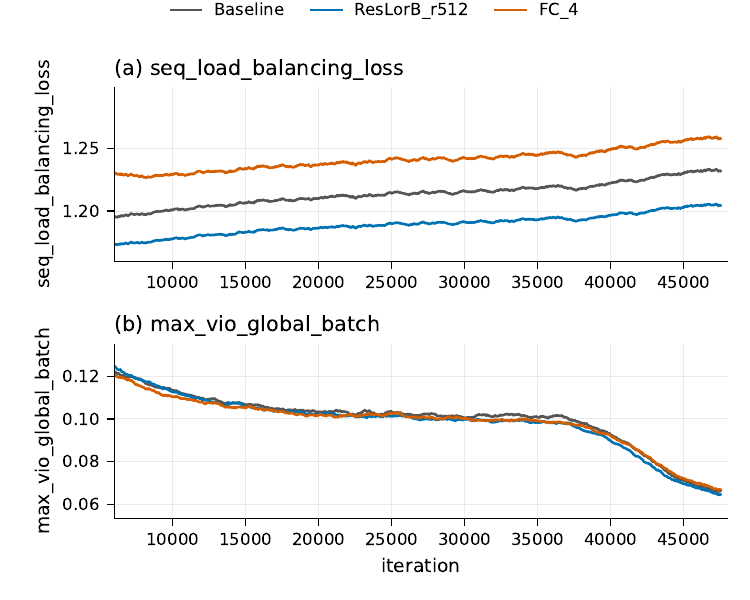}

        \small (a) Pre-Norm
    \end{minipage}
    \hfill
    \begin{minipage}{0.49\textwidth}
        \centering
        \includegraphics[width=\linewidth]{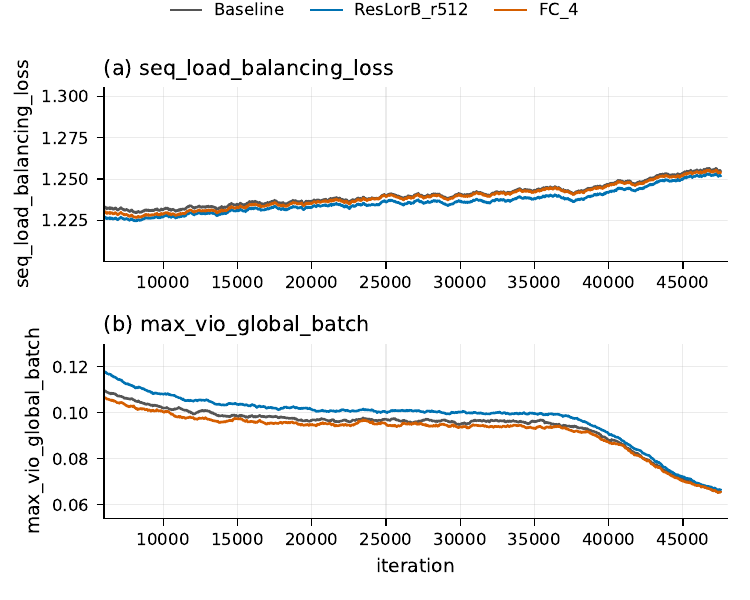}

        \small (b) Sandwich-Norm
    \end{minipage}

    \caption{
MoE load balancing behavior of ResLorB and the baseline under different normalization schemes.
The upper and lower plots show the sequence-level load balancing loss and maximum routing violation, respectively.
ResLorB closely follows the baseline in both metrics, indicating that the low-rank branch does not interfere with expert routing behavior.
}
    \label{fig:load_balancing}
\end{figure*}

Fig.~\ref{fig:load_balancing} presents the training dynamics of these metrics under different normalization schemes and architectural settings.
Across both Pre-Norm and Sandwich-Norm configurations, ResLorB exhibits nearly identical load balancing behavior compared with the baseline model, with negligible differences in both metrics throughout training.
These results indicate that the low-rank branch does not introduce additional routing imbalance and preserves stable MoE routing behavior.

\subsection{More Analysis}
\label{app subsec more analysis}
\paragraph{Adjacent-Layer Cosine Similarity}

\begin{figure}[tb]
\centering
\includegraphics[width=0.9\columnwidth]{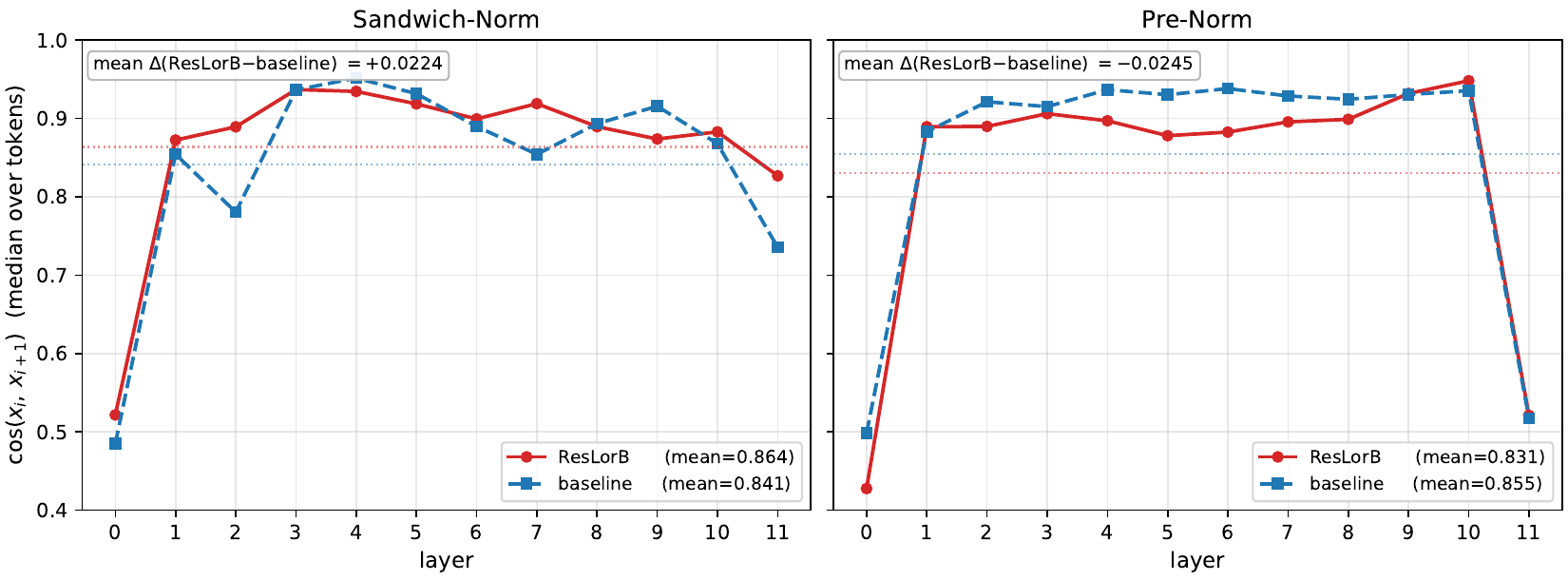}
\caption{
Median cosine similarity between the input and output representations of consecutive Transformer blocks.
The left and right panels correspond to Sandwich-Norm (left) and Pre-Norm (right), respectively.
Each panel compares ResLorB with the baseline.
Under Pre-Norm, ResLorB generally exhibits lower cosine similarity across layers, while the effect is less uniform under Sandwich-Norm.
}
\label{fig:block_cossim}
\end{figure}

We examine the median cosine similarity between the representations at consecutive Transformer blocks.
Fig.~\ref{fig:block_cossim} compares ResLorB with the baseline under Pre-Norm and Sandwich-Norm settings.
Under Pre-Norm, ResLorB generally exhibits lower cosine similarity across layers, indicating less redundant transformations between consecutive blocks.
Under Sandwich-Norm, the effect is less uniform, with the cosine similarity varying across layers.
This suggests that the normalization scheme can have a more complex influence on inter-layer representation similarity, while ResLorB generally maintains a comparable level of representation similarity to the baseline.

\begin{figure}[tb]
\centering
\includegraphics[width=0.9\columnwidth]{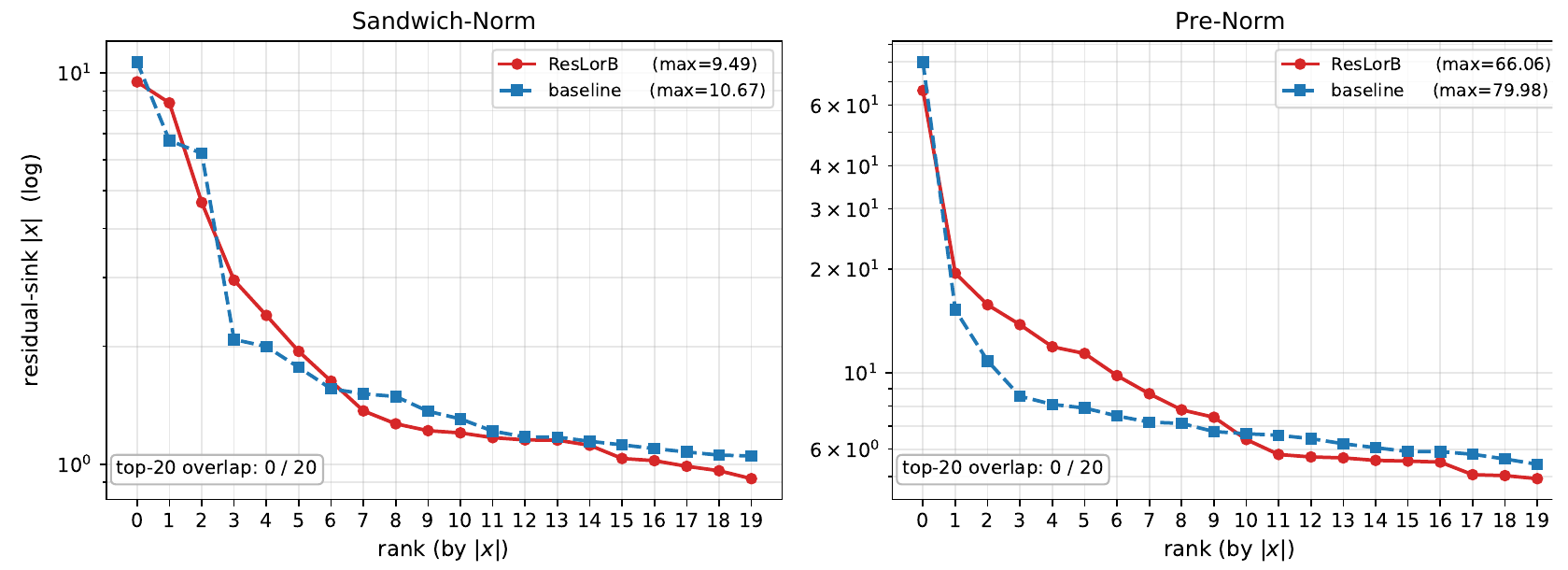}
\caption{
Mean absolute activation of the top-20 hidden dimensions ranked by their average magnitude across tokens and layers under Sandwich-Norm (left) and Pre-Norm (right).
ResLorB reduces the magnitude of the most dominant dimensions while redistributing activation magnitude toward middle-ranked dimensions.
}
\label{fig:sink_perlayer_dim}
\end{figure}

\paragraph{Residual Sink}

The low-rank branch in ResLorB structurally resembles a two-layer additive gate \citep{qiu2026gated}, which motivates us to further examine its effect on residual sinks, following the analysis of \citet{qiu2026unified}.
We consider two complementary statistics: (1) the mean absolute activation of each hidden dimension across all tokens and layers, and (2) the maximum absolute activation within each layer.

Fig.~\ref{fig:sink_perlayer_dim} compares the top-20 dimensions ranked by their mean absolute activation between ResLorB and the baseline.
The results are shown under both Sandwich-Norm and Pre-Norm.
ResLorB consistently reduces the magnitude of the most dominant dimension, while dimensions in the middle ranks tend to exhibit slightly larger magnitudes and those in the lower ranks tend to exhibit smaller magnitudes than the baseline.
This suggests a more balanced distribution of activation magnitude across dimensions, which may be related to the finer-grained neuron-level interactions introduced by the low-rank branch.

\begin{figure}[tb]
\centering
\includegraphics[width=0.9\columnwidth]{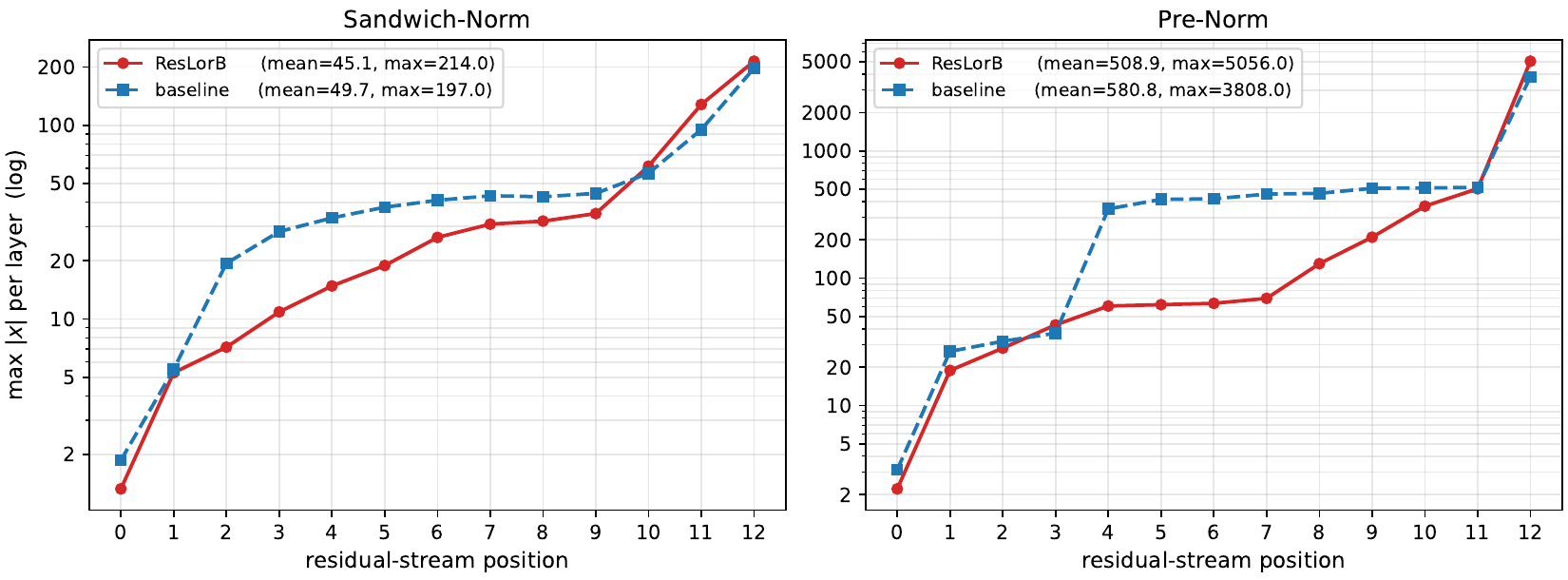}
\caption{
Maximum absolute activation at each Transformer layer under Sandwich-Norm (left) and Pre-Norm (right).
ResLorB generally exhibits smaller maximum activations across layers, while larger outlier activations may still occur at the deepest layers.
}
\label{fig:sink_perlayer_max}
\end{figure}

We further examine the maximum absolute activation at each layer in Fig.~\ref{fig:sink_perlayer_max}.
For the 12-layer DeepSeek-V3-style 3B model, ResLorB generally exhibits smaller maximum activations than the baseline across most layers, with the main exceptions occurring at the deepest layers.
In particular, the largest activation is observed at the final layer, where ResLorB produces a larger maximum than the baseline.
Nevertheless, the mean maximum activation across layers is lower with ResLorB, suggesting an overall tendency to alleviate residual sinks, while potentially introducing outlier activations in specific deep layers.


\subsection{Ablations on Initialization}
\label{app subsec more ablations}

\begin{figure}[tb]
\centering

\begin{minipage}{0.48\columnwidth}
\centering
\includegraphics[width=\columnwidth]{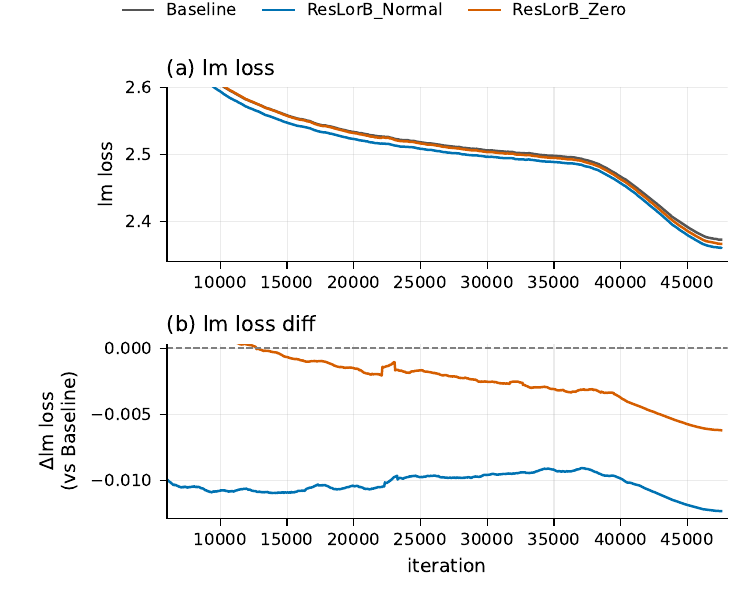}
\caption*{(a) Pre-Norm}
\end{minipage}
\hfill
\begin{minipage}{0.48\columnwidth}
\centering
\includegraphics[width=\columnwidth]{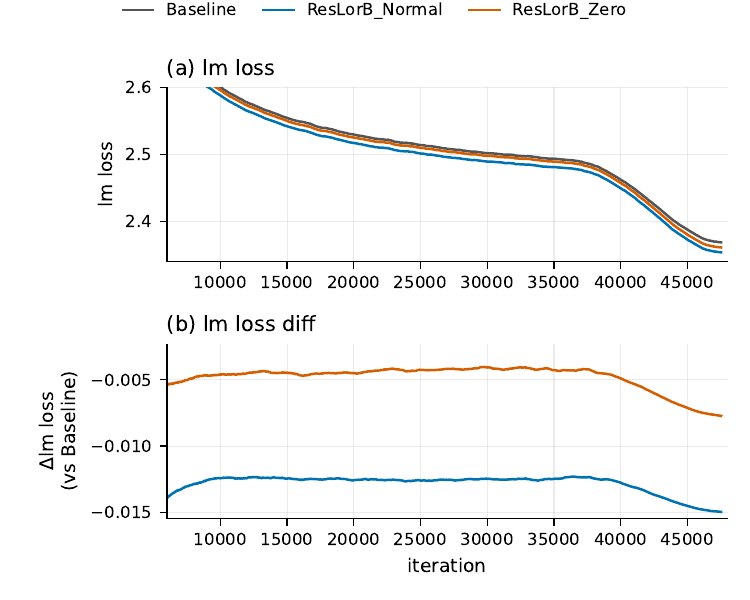}
\caption*{(b) Sandwich-Norm}
\end{minipage}

\caption{
Effect of initialization strategies for the low-rank branch.
Default weight initialization consistently outperforms zero initialization under both normalization schemes.
}
\label{fig:init_ablation}
\end{figure}

We now study the effect of initialization for the low-rank branch.
Following the common practice in parameter-efficient fine-tuning methods such as LoRA, one natural choice is to initialize the branch output to zero, which allows the model to start from the original architecture.
We compare this strategy with the default initialization, where the low-rank matrices are initialized in the same way as other trainable weights.

Fig.~\ref{fig:init_ablation} shows the training curves under both normalization schemes.
The default initialization consistently achieves better performance than zero initialization.
This suggests that, unlike parameter-efficient adaptation settings where preserving the pretrained model behavior is desirable, allowing the low-rank branch to participate from the beginning is more beneficial during large-scale pretraining.

\end{document}

%% file: math_commands.tex
\usepackage{amsmath,amsfonts,bm}

\def\eqref#1{equation~\ref{#1}}

\def\1{\bm{1}}

\DeclareMathAlphabet{\mathsfit}{\encodingdefault}{\sfdefault}{m}{sl}
\SetMathAlphabet{\mathsfit}{bold}{\encodingdefault}{\sfdefault}{bx}{n}

